\documentclass[10pt,twocolumn,letterpaper]{article}
\usepackage[pagenumbers]{cvpr}
\usepackage{booktabs}
\usepackage{tabularx}
\usepackage{array}
\usepackage{bbm}

\usepackage{times}
\usepackage{epsfig}
\usepackage{graphicx}
\usepackage{amsmath,amssymb}
\usepackage{booktabs}
\usepackage{multirow}
\usepackage{array}
\usepackage{microtype}
\usepackage{enumitem}
\newcommand{\method}{PhotonJEPA\xspace}

\usepackage{xspace}
\usepackage{adjustbox}
\setlist[itemize]{leftmargin=*,topsep=2pt,itemsep=1pt}

\renewcommand{\paragraph}[1]{%
    \par\vspace{2mm}%
    \noindent\textbf{#1}\enspace\ignorespaces%
}

\definecolor{cvprblue}{rgb}{0.21,0.49,0.74}
\usepackage[pagebackref,breaklinks,colorlinks,allcolors=cvprblue]{hyperref}
\hypersetup{pdftitle={PhotonJEPA: Self-Supervised Learning in Low Light with Single-Photon Cameras},
            pdfauthor={Tzofi Klinghoffer, Siddharth Somasundaram, Paul Pu Liang, Ramesh Raskar}}
\def\confName{CVPR}
\def\confYear{2027}
\title{PhotonJEPA: Self-Supervised Learning in Low Light with Single-Photon Cameras}

\author{
\begin{tabular}[t]{@{}c@{}}
Tzofi Klinghoffer \quad
Siddharth Somasundaram  \quad
Paul Pu Liang \quad
Ramesh Raskar
\\[0.6em]
Massachusetts Institute of Technology
\end{tabular}
}

\begin{document}

\twocolumn[{%
\renewcommand\twocolumn[1][]{#1}%
\maketitle
\vspace{-8mm}
    \centering
    \captionsetup{type=figure}
    \includegraphics[width=0.95\textwidth]{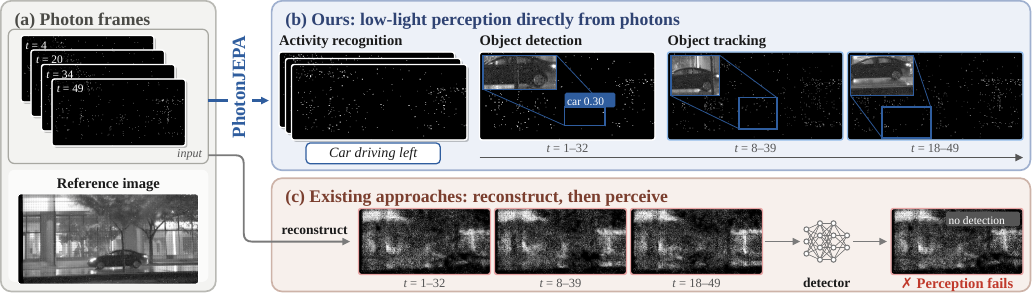}
    \vspace{-2mm}
    \captionof{figure}
    {
    \textbf{Direct low-light perception from photons.} (a) Single-photon cameras record individual photon detections as binary frames at 10–100 kHz, enabling high-speed vision in extremely low light. (b) We introduce PhotonJEPA, which enables activity recognition, object detection, and tracking directly from photons, without reconstructing images. (c) Existing approaches typically reconstruct images before performing perception. At extremely low photon counts, unreliable reconstruction can cause downstream perception to fail. 
    \label{fig:teaser}
    }
    \vspace{3mm}
}]

\maketitle
\begin{abstract}
Single-photon cameras record binary photon detections rather than image intensities. In extremely low light, individual frames contain little recognizable structure. Existing methods typically reconstruct intensity images before applying vision models, but reconstruction becomes unreliable when photons are scarce and objects move. We instead ask: \textit{can a video foundation model learn to perceive directly from sparse photon measurements?} We introduce \method, a self-supervised adaptation of V-JEPA for single-photon cameras. A photon adapter learns to convert binary measurements into spatiotemporal tokens, while a masked student learns to predict features from a teacher observing an independent, higher-flux photon realization, without reconstruction or task labels. These features support activity recognition, detection, and tracking through lightweight supervised probes. Across simulated and real low-light data, \method outperforms baselines on activity recognition and detection, and is competitive on tracking. Analysis reveals that PhotonJEPA encodes correspondences over time. Our results demonstrate that pretrained video representations can transfer to sparse photon measurements, offering an alternative to reconstruct-first low-light perception.
\end{abstract}

\vspace{-4mm}
\section{Introduction}
\label{sec:intro}
\vspace{-2mm}

Perception under high-speed and low-light conditions is a major challenge for computer vision. High frame rates require short exposure times, leaving very few photons to form an image. Longer exposures can improve signal-to-noise ratio (SNR), but introduce motion blur that obscures fast-moving objects. This tradeoff makes it difficult to reliably perceive highly dynamic scenes under severe photon scarcity.

Single-photon avalanche diode (SPAD) cameras have emerged as a promising solution for this high-speed, low-light regime due to their single-photon sensitivity, minimal read noise, and high temporal precision. These sensors record individual photon detections as binary frames at 10-100 kHz. However, under photon-starved conditions, these measurements are sparse and fundamentally limited by shot noise, making it challenging to extract scene information. 

A common approach to extracting scene information from sparse photon measurements is to first reconstruct intensity images. The basic idea is to integrate photons in a motion-aware manner \cite{ma2020qbp, sundar2024generalized, sundar2026quanta, seets2021motion, zhang2024streaming, liu2024bit2bit, chennuri2024quiver}, improving SNR without incurring motion blur. These reconstructed images can then be processed using conventional computer vision models. However, this intermediate reconstruction step can become a bottleneck under extreme photon scarcity, as recovering a high-quality image may require substantially more photons than are necessary for a downstream perception task. This raises a natural question: \emph{can we perform high-level visual perception directly from sparse photon measurements, without first reconstructing intensity images?}  

In this work, we introduce \textit{PhotonJEPA}, a self-supervised technique for learning visual representations directly from photon measurements. Our approach learns features from photon streams that can be adapted to downstream vision tasks through task probes, without requiring intermediate image reconstruction. By bypassing this reconstruction step, PhotonJEPA enables visual perception at photon budgets where conventional image-based pipelines struggle.

Learning visual representations directly from photon measurements presents two key challenges. First, unlike images and videos, single-photon measurements lack the large and diverse datasets needed to train foundation models from scratch. Second, the sparse and stochastic nature of photon detections makes it difficult to learn meaningful spatiotemporal scene structure, particularly under severe photon scarcity.

We address these challenges by adapting pretrained visual foundation models to single-photon measurements through self-supervised learning. Specifically, we train a student encoder on sparse photon observations to predict masked latent features from a teacher receiving an independent, higher-photon-budget observation of the same scene. By learning to predict features from a more informative observation, the student is encouraged to capture underlying scene information rather than stochastic variations in photon detections. This training procedure requires neither task labels nor clean-image supervision, and only the student is used at inference.

We evaluate PhotonJEPA through downstream perception tasks and analyses of its learned representations. Using task-specific probes trained with limited labeled data, we demonstrate that these representations support activity recognition, object detection, and tracking across a wide range of photon budgets. We further show that the adapted models identify temporal correspondences in sparse photon streams. Our contributions are summarized as follows:

\begin{enumerate}
    \item \textbf{Self-supervised learning from photons:}
    We introduce PhotonJEPA, adapting pretrained visual foundation
    models to sparse photon measurements without task labels or
    clean images, enabling perception without reconstruction.

    \item \textbf{Photon-efficient perception:}
    A shared encoder supports activity recognition, detection, and tracking across photon budgets, outperforming reconstruction-based and unadapted baselines on activity recognition and detection.

    \item \textbf{Analysis of temporal processing:}
     We show that our features form motion-aligned correspondences across time, even at light as low as 0.01 photons per pixel (PPP).
\end{enumerate}

\vspace{-2mm}
\paragraph{Limitations.} While PhotonJEPA avoids the need for image reconstruction, it remains constrained by the information available - at sufficiently low photon levels, even task-relevant scene information may be too sparse for reliable perception. While our approach performs well on short sequences, it does not fully exploit the benefits of longer temporal observations, which could accumulate more light.

\begin{figure*}[t]
    \centering
    \includegraphics[width=0.95\textwidth]{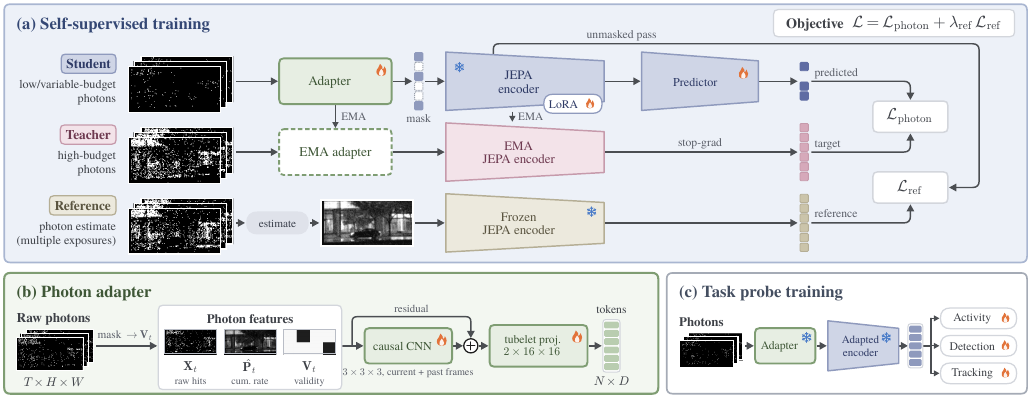}
    \vspace{-2mm}
    \caption{\textbf{PhotonJEPA.} (a) We adapt the pretrained encoder of a video foundation model (V-JEPA 2.1~\cite{murlabadia2026vjepa21}) to operate directly on \textit{individual photon detections}. A student predicts the features of an exponential-moving-average teacher from masked photon observations. Student and teacher receive independent captures of the same scene, with a higher photon budget for the teacher. An optional reference stream aligns the student's unmasked features with those that the frozen pretrained encoder extracts from a multi-exposure photon estimate, keeping the adapted encoder close to its original feature space. (b) A \textit{photon adapter} converts photons and their accumulated history into encoder tokens. (c) After adaptation, the adapter and encoder are frozen, and a lightweight probe is trained for each perception task on limited labeled data.
   }
    \label{fig:method}
    \vspace{-6mm}
\end{figure*}

\section{Related Work}
\label{sec:related}

\paragraph{Passive single-photon imaging.}
Numerous methods have been developed to reconstruct
high-speed video from single-photon measurements.
These include approaches that align and merge photon
bursts~\cite{ma2020qbp,ma2023burst, sundar2023sodacam},
parameterize videos using neural networks
~\cite{liu2024bit2bit,xie2026interphotonlimited},
and adapt photon integration based on scene dynamics
~\cite{seets2021motion,sundar2024generalized,
sundar2026quanta}.
Other methods exploit photon arrival statistics for
high-dynamic-range imaging and high-speed videography
~\cite{ingle2019highflux,ingle2021interphoton,
wei2023ultrawideband,yan2026spatiotemporal}.
Learned reconstruction methods improve video restoration
~\cite{chennuri2024quiver,zhang2024streaming},
while generative approaches leverage learned priors
to recover plausible scene content under photon
sparsity~\cite{chennuri2025qudi,garg2026gqir,
lee2026manyworlds}. Unlike these techniques, we operate in a low-light regime where reconstruction is challenging.

\paragraph{Perception from photon streams.}
Prior work has explored extracting task-relevant
information from photon measurements without
requiring faithful image reconstruction.
These include methods for classification and depth
estimation~\cite{gnanasambandam2020classification,
goyal2021photon}, detection and tracking
~\cite{ma2023burst}, and motion and geometry estimation
~\cite{gupta2023eulerian,liu2026quantaflow,
jungerman2026radiance}.
Quanta Neural Networks (QNNs) adapt existing vision
networks to photon streams through recurrent temporal
integration, emphasizing computational efficiency
~\cite{sundar2025qnn}.
In contrast, our work focuses on photon-efficient
self-supervised learning of transferable representations
from unlabeled photon observations, enabling diverse
perception tasks without image reconstruction.

\paragraph{Visual representation learning across modalities.}
Self-supervised visual representation learning has
advanced through self-distillation~\cite{caron2021dino},
masked reconstruction~\cite{he2022mae,tong2022videomae},
and latent prediction~\cite{assran2025vjepa2,
murlabadia2026vjepa21}.
Beyond conventional images, ImageBind aligns different
sensing modalities with visual representations using
paired RGB observations~\cite{girdhar2023imagebind}.
For event cameras, Masked Event Modeling learns
representations through self-supervised pretraining
on unlabeled event data~\cite{klenk2024mem},
while EventCLIP adapts pretrained CLIP features
by converting events into image-like representations
and applying lightweight feature adaptation
~\cite{wu2023eventclip}.
Our work extends self-supervised representation
learning to sparse single-photon measurements,
learning transferable features for perception
under extreme low-light conditions.

\section{Primer on Single-Photon Imaging}
\label{sec:background}

Single-photon avalanche diode (SPAD) cameras detect
individual photons at frame rates reaching approximately
100 kHz. Unlike conventional cameras that integrate
incident light to measure intensity, SPAD cameras produce
binary frames indicating whether at least one photon
was detected at each pixel during an exposure.

Let $\mathbf{X}_t(x,y)\in\{0,1\}$ denote the binary
photon measurement at pixel $(x,y)$ and time $t$.
The probability of detecting a photon is
\begin{equation}
    P(\mathbf{X}_t(x,y)=1)
    = 1-\exp(-\eta\Phi_t(x,y)\Delta t),
\end{equation}
where $\Phi_t(x,y)$ is the incident photon flux,
$\eta$ is the photon detection efficiency, and
$\Delta t$ is the exposure duration.
In the low-light regime, where
$\eta\Phi_t(x,y)\Delta t\ll 1$, photon detections
are sparse and dominated by photon shot noise.

Accumulating photon detections over time provides
additional evidence about the underlying scene.
The cumulative photon count at time $t$ is
\begin{equation}
    \mathbf{C}_t(x,y)
    = \sum_{\tau=1}^{t}\mathbf{X}_\tau(x,y).
    \label{eq:integration}
\end{equation}
While accumulation improves the statistical reliability
of photon measurements, it can also obscure temporal
structure when objects move. Conversely, individual
binary frames preserve fine temporal information but
contain limited photon evidence. This tradeoff motivates
learning representations that exploit both instantaneous
and accumulated photon measurements, even if image reconstruction is infeasible.

\section{Learning Representations from Photons}

Our goal is to adapt representations learned by large-scale
pretrained video encoders to sparse single-photon measurements.
We seek features that remain consistent across photon budgets,
enabling robust visual perception even under photon-starved
conditions. Rather than reconstructing intensity images as
an intermediate representation or relying on task-specific
labels, we achieve this through self-supervised learning
directly in feature space.

\paragraph{Architecture overview.}
As illustrated in \cref{fig:method}, PhotonJEPA operates
on temporal chunks of photon detection frames
$\mathbf{X}\in[0,1]^{T\times H\times W}$,
where $T$, $H$, and $W$ denote the number of frames,
height, and width, respectively. Each frame averages $K$ binary exposures, which adjusts the temporal resolution and photon budget; $K=1$ yields binary frames.
A learnable photon adapter
transforms these measurements into tokens compatible with
a pretrained video encoder, which produces spatiotemporal
features $\mathbf{H}\in\mathbb{R}^{N\times D}$, where
$N$ is the number of tokens and $D$ is the feature
dimensionality. These features can be transferred to
downstream perception tasks.

We jointly train the photon adapter and fine-tune the
pretrained encoder using a self-supervised architecture
comprising a student stream, a teacher stream, and an
optional reference stream. The student processes
photon-starved measurements and learns to predict features
extracted by the teacher from an independent observation
of the same scene with a higher photon budget. The student
and teacher share the same architecture, with the teacher's
parameters updated as an exponential moving average of
the student's parameters. When an independent,
higher-photon-count observation is available, the optional
reference stream further encourages alignment with
representations of an intensity estimate produced by the
original pretrained encoder.

\subsection{Tokenization via Photon Adapter}
\label{sec:adapter}

Pretrained video encoders are designed to process conventional
intensity images, whereas SPAD cameras produce sparse binary
photon detections dominated by photon shot noise. To bridge
this gap, we introduce a photon adapter that
transforms sparse photon measurements into spatiotemporal
tokens compatible with a pretrained video encoder. It consists of two stages:
deterministic photon-statistics extraction and learnable
spatiotemporal tokenization.

\paragraph{Deterministic photon statistics.}
Individual binary photon frames contain limited information about the underlying scene, as photon shot noise can obscure spatial and temporal structure. Accumulating photon detections over time can reveal this structure, while retaining raw detections preserves the finest temporal information. We therefore provide the learnable tokenizer with two complementary representations: the raw photon detections $\mathbf{X}_t$ and cumulative detection rate
\begin{equation}
    \hat{\mathbf{P}}_t =
    \frac{\sum_{\tau=1}^{t}\mathbf{V}_\tau \odot \mathbf{X}_\tau + \frac{1}{2}}
         {\sum_{\tau=1}^{t}\mathbf{V}_\tau + 1},
\end{equation}
where $\mathbf{V}_t\in\{0,1\}^{H\times W}$ is a measurement-validity mask, and $\odot$ and the division are element-wise. $\hat{\mathbf{P}}_t$ is a Jeffreys-smoothed estimate of each pixel's per-exposure detection probability over frames $1,\ldots,t$ (the exact posterior mean for $K=1$); unlike the raw count $\mathbf{C}_t$ (Eq. 2), it remains in $(0,1)$ regardless of $t$ or masking. During masked training, $\mathbf{V}_t$ excludes masked measurements; otherwise, $\mathbf{V}_t=\mathbf{1}$. We concatenate the masked raw detections, detection rate, and validity mask, $\mathbf{Q}_t = [\mathbf{V}_t \odot \mathbf{X}_t, \hat{\mathbf{P}}_t, \mathbf{V}_t] \in \mathbb{R}^{H\times W\times 3}$, and stack them over time to obtain $\mathbf{Q}\in\mathbb{R}^{T\times H\times W\times 3}$.

\paragraph{Learnable tokenization.}
We use a learnable tokenizer $A_\psi$, parameterized by
$\psi$, to transform the photon features $\mathbf{Q}$
into tokens compatible with the pretrained video encoder.
The tokenizer consists of a causal residual 3D convolutional
stem followed by a learned spatiotemporal projection.
The convolutional stem extracts local features by combining
photon measurements across neighboring spatial and temporal
locations, using only current and preceding measurements.
The projection aggregates these features into spatiotemporal
patches and maps them into the pretrained encoder's
embedding space. The resulting tokens are
\vspace{-1mm}
\begin{equation}
    \mathbf{U}=A_\psi(\mathbf{Q})
    \in\mathbb{R}^{N\times D},
\end{equation}
\vspace{-1mm}
where $N=(T/2)(H/16)(W/16)$ is the number of tokens
and $D=1024$ is the embedding dimension.
The projection is initialized from the pretrained RGB patch embedding collapsed to grayscale, and the stem's final layer is zero-initialized, so that adaptation starts from the pretrained patch embedding applied to a grayscale photon input. The stem and projection are then optimized jointly during adaptation.

\subsection{Self-Supervised Training Procedure}
\label{sec:training}

We jointly train the photon adapter and adapt the pretrained
video encoder through trainable low-rank (LoRA) updates \cite{hu2021lora} using a
self-supervised student-teacher framework. The student learns
to predict features extracted from an independent photon
observation of the same scene, encouraging consistent representations across photon budgets. An optional
reference stream provides additional supervision to preserve
the visual representations learned during pretraining.

\paragraph{Training observations.}
During training, we use two independent photon
observations, $\mathbf{X}^{s}$ and $\mathbf{X}^{t}$,
for the student and teacher, respectively. These observations
share the same scene content and spatiotemporal coordinates
but contain independent photon detections. The student
receives observations at varying photon budgets, while the
teacher receives observations at a fixed, higher photon budget,
providing less noisy feature targets. The primary training
objective requires neither task labels nor clean intensity images.

\paragraph{Student stream.}
Following V-JEPA \cite{murlabadia2026vjepa21, assran2025vjepa2}, we partition the spatiotemporal token
grid into visible positions $\mathcal{V}$ and masked
positions $\mathcal{M}$. Masking is applied to the student
photon measurements $\mathbf{X}^{s}$ before computing
photon statistics. The corresponding validity mask
$\mathbf{V}^{s}$ ensures that masked photon detections
do not contribute to the raw-hit or cumulative-count channels.
We denote the resulting masked-input features by
$\widetilde{\mathbf{Q}}^{s}$, retaining the full
spatiotemporal grid. The photon adapter $A_\psi$
transforms these features into tokens, and the adapted
video encoder $F_\theta$ processes the visible tokens.
A learnable predictor $P_\phi$ then estimates features
at the masked positions $\mathcal{M}$:
\vspace{-1mm}
\begin{equation}
    \hat{\mathbf{H}}^{s}_{\mathcal{M}} =
    P_\phi\left(
    F_\theta( [A_\psi(\widetilde{\mathbf{Q}}^{s})]_{\mathcal{V}} ),
    \mathcal{M}
    \right),
\end{equation}
\vspace{-1mm}
where $\psi$, $\theta$, and $\phi$ denote the adapter,
encoder, and predictor parameters, respectively.

\paragraph{Teacher stream.}
The teacher has the same photon adapter and video encoder
architecture as the student but processes the unmasked
observation $\mathbf{X}^{t}$. Its parameters are maintained
as an exponential moving average (EMA) of the student
parameters rather than updated through gradient descent.
The teacher features are
\vspace{-1mm}
\begin{equation}
    \mathbf{H}^{t} =
    F_{\bar{\theta}}(A_{\bar{\psi}}(\mathbf{Q}^{t})),
\end{equation}
\vspace{-1mm}
where $\mathbf{Q}^{t}$ denotes the photon features computed
from the teacher observation, and $\bar{\theta}$ and
$\bar{\psi}$ denote the EMA parameters of the encoder
and adapter, respectively.

\paragraph{Optional reference stream.}
An optional reference stream encourages the adapted
representations to remain aligned with those of the
original pretrained video encoder. A frozen copy $F_0$
of the original encoder processes an intensity estimate
$\mathbf{I}^{r}$ obtained from an independent,
higher-photon-count observation through its original
image tokenization interface, producing features
$\mathbf{H}^{r}=F_0(\mathbf{I}^{r})$.
When this stream is used, the unmasked student observation
$\mathbf{X}^{s}$ is also passed through the photon adapter
and encoder, producing
$\mathbf{H}^{s}=F_\theta(A_\psi(\mathbf{Q}^{s}))$,
where $\mathbf{Q}^{s}$ denotes the features computed
without masking. 

\paragraph{Masked photon prediction loss.}
The primary objective aligns the student predictions with
the teacher features at masked positions:
\vspace{-1mm}
\begin{equation}
    \mathcal{L}_{\mathrm{photon}} =
    \frac{1}{|\mathcal{M}|D}
    \sum_{i\in\mathcal{M}}
    \left\|
    \hat{\mathbf{H}}^{s}_i -
    \operatorname{LN}(\mathbf{H}^{t}_i)
    \right\|_1,
\end{equation}
\vspace{-1mm}
where $D$ is the feature dimension, $i$ indexes
spatiotemporal token positions, and $\operatorname{LN}$
denotes layer normalization across feature dimensions.

\begin{figure*}[t]
    \centering
    \includegraphics[width=0.9\textwidth]{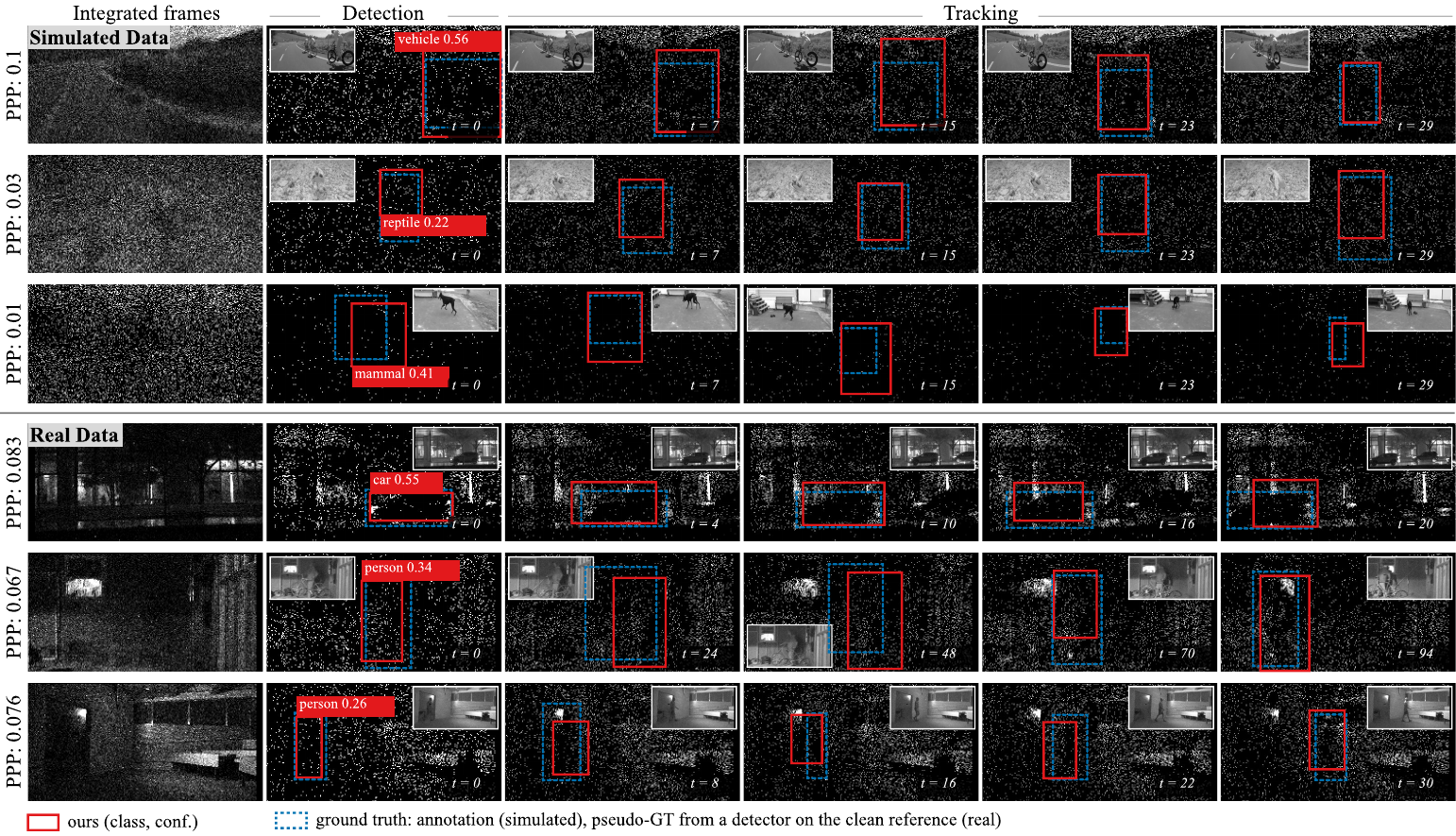}
    \vspace{-2mm}
    \caption{\textbf{Qualitative results.}
    PhotonJEPA performs perception in simulated (rows 1-3) and real (rows 4-6) scenes.
    Integrated frames (left) sum the 32 binary frames in each input window and show heavy motion blur. For detection, we overlay predicted boxes and classes on the window's final binary frame. For tracking, initialized here from the detector's prediction (quantitative results use the ground-truth first-frame box), we overlay boxes over time on the sum of two consecutive binary frames, matching the tracker's two-frame prediction interval.}
    \label{fig:real_results}
    \vspace{-4mm}
\end{figure*}

\paragraph{Reference alignment loss.}
When the optional reference stream is used, we align
the unmasked student features $\mathbf{H}^{s}$ with
the reference features $\mathbf{H}^{r}$ using
\vspace{-1mm}
\begin{equation}
    \mathcal{L}_{\mathrm{ref}}
    = \frac{1}{|\mathcal{J}|}
    \sum_{i\in\mathcal{J}}
    \ell_{\mathrm{smoothL1}}\big(
    \operatorname{LN}(\mathbf{H}^{s}_i),
    \operatorname{LN}(\mathbf{H}^{r}_i)
    \big),
\end{equation}
\vspace{-1mm}
where $\mathcal{J}$ denotes the token positions valid
in both streams and $\ell_{\mathrm{smoothL1}}$ is the
Smooth L1 loss, averaged over feature dimensions
\cite{girshick2015fast}. This loss is quadratic for
small differences and linear for larger differences.

\paragraph{Optimization.}
The complete objective combines the masked photon
prediction loss with the optional reference alignment loss:
\vspace{-1mm}
\begin{equation}
    \mathcal{L} =
    \mathcal{L}_{\mathrm{photon}}
    + \lambda_{\mathrm{ref}}\mathcal{L}_{\mathrm{ref}},
\end{equation}
\vspace{-1mm}
where $\lambda_{\mathrm{ref}}=0$ when the reference stream
is not used. We use the reference stream and ablate it in \cref{sec:ablations}. Gradients update the student photon adapter,
predictor, and LoRA updates to the pretrained
encoder, while the original backbone weights remain frozen.
The teacher parameters are updated through an EMA of the
student parameters:
\begin{equation}
    (\bar{\theta},\bar{\psi}) \leftarrow
    m(\bar{\theta},\bar{\psi})
    +(1-m)(\theta,\psi),
\end{equation}
where $m$ is the EMA momentum coefficient. The EMA applies
to the effective encoder parameters, including the learned
low-rank updates, while the reference encoder remains frozen
throughout training.

\subsection{Task-Specific Probes and Inference}
\label{sec:downstream}

After self-supervised adaptation, we transfer the learned
photon representations to downstream perception tasks.
We retain the student photon adapter $A_\psi$ and adapted
video encoder $F_\theta$, while discarding the teacher,
predictor, and optional reference stream. Given an unmasked
photon observation $\mathbf{X}$, we compute the photon
features $\mathbf{Q}$ and extract representations
$\mathbf{H}=F_\theta(A_\psi(\mathbf{Q}))$.
For each downstream task, a task-specific probe maps
these features to predictions. Only the task-specific
probes are trained using labeled data; the photon adapter
and adapted encoder remain frozen.

We evaluate the learned representations on activity recognition, object detection, and single-object tracking. Activity recognition uses an attentive probe that pools spatiotemporal tokens with learned queries, while detection and tracking retain spatial feature information. Detection uses a CenterNet-style head (center heatmap, size, and offset) on top of dilated context blocks and an upsampling decoder, and tracking uses a template-conditioned transformer head whose template is pooled from the first-frame target box. 

\section{Experiments}
\label{sec:experiments}

We evaluate whether a single self-supervised photon representation can support high-level perception as photon flux decreases. Perception tasks include activity recognition, object detection, and tracking. For each, we evaluate performance across three flux levels: 0.01, 0.03, and 0.1 PPP. 

\subsection{Experimental Setup}

\vspace{1mm}
\noindent
\textbf{Photon simulation.}
We simulate an ideal binary SPAD from RGB images for training and evaluation.
Each grayscale video frame is sRGB-linearized and scaled so that its mean radiance equals a target flux (photons per pixel per binary exposure, PPP).
Each pixel then fires with probability $1-e^{-\lambda}$, where $\lambda$ is its expected photon count.

\vspace{1mm}
\noindent
\textbf{Pre-training dataset.}
The training dataset has 163{,}742 SSv2 clips~\cite{goyal2017something},
1{,}787 ImageNet-VID clips~\cite{russakovsky2015imagenet},
39 VisionSIM clips~\cite{jungerman2026visionsim},
138{,}961 Kinetics-400 clips~\cite{kay2017kinetics},
and 918 LaSOT training clips~\cite{fan2021lasot}.
Training windows have 32 frames, each averaging $K\in\{1,2,4\}$ independent binary exposures of the same video frame.
The student's PPP is sampled from $\{0.005,0.01,0.03,0.1,0.3\}$. The teacher PPP is 0.3. 
The reference image sums 64 PPP-0.3 exposures.

\subsubsection{Evaluation}
\label{sec:evaluation}

To evaluate learned features, we freeze the encoder and train a separate probe for each task and photon flux, PPP $\in\{0.01,0.03,0.1\}$.
Each probe is trained on labeled data at a single PPP and evaluated on held-out data at the same PPP.
We evaluate activity recognition, object detection, and tracking on simulated and real-world data.
Below, we describe the evaluation datasets, metrics, and baselines.

\vspace{1mm}
\noindent
\textbf{Simulated evaluation datasets.}
Activity recognition is evaluated on 5,171 held-out clips from the SSv2 dataset \cite{goyal2017something}, which contains 174 activity categories.
Detection is evaluated on 3,403 frames from 220 validation videos from ImageNet-VID~\cite{russakovsky2015imagenet}. The 30 classes are merged into five coarse groups (vehicle, land mammal, bird, reptile, whale) since fine-grained classes rely on color and texture that grayscale photon frames lack.
Tracking is evaluated on 70 clips from LaSOT~\cite{fan2021lasot}. Probes are trained with 8,700, 906, and 280 videos for activity recognition, detection, and tracking, respectively.
Data is simulated as described above.

\vspace{1mm}
\noindent
\textbf{Real-world evaluation datasets.}
We use the probes trained in simulation to evaluate on real 1-bit SwissSPAD2 captures from two sources: photoev~\cite{sundar2024generalized} traffic scenes at about 95\,kHz and Burst Vision~\cite{ma2023burst} bicycle and walking scenes, nominally 10--16\,kHz.
Every 1/30\,s we take one native binary exposure, giving 32-frame windows at 30\,Hz.
Lower flux is produced by binomial thinning, keeping each photon with probability $f\in\{1,0.3,0.1\}$.
We report the realized PPP, $-\ln(1-\bar q)$, where $\bar q$ is the mean bit in the window.

\begin{table*}[t]
\centering
\caption{\textbf{Quantitative results.} PhotonJEPA outperforms all baselines on activity recognition and detection at every light level, and leads on tracking at the two lowest levels. Baselines include frozen V-JEPA 2.1 with identical probes and training budgets on raw photons, short accumulations, calibrated accumulation, or reconstructed images; task specialists (TSM~\cite{lin2019tsm}, Faster R-CNN~\cite{ren2015faster}, OSTrack~\cite{ye2022joint}), frozen or fine-tuned on reconstructions; and QNN~\cite{sundar2025qnn} and V-JEPA 2.1 (with our adapter) trained with task supervision on photons. Clean references use intensity images. Results are at $K=1$ (see \cref{fig:k_n} and supp. for other values of $K$). Bold: best photon-input result per row.}
\vspace{-2mm}
\small
\setlength{\tabcolsep}{3pt}
\renewcommand{\arraystretch}{1.05}
\begin{adjustbox}{max width=\textwidth}
\begin{tabular}{@{}lc*{11}{c}@{}}

\toprule
& & \multirow{2}{*}{\textbf{Our Method}}
& \multicolumn{4}{c}{Frozen V-JEPA 2.1 + task probes}
& \multicolumn{4}{c}{Task-specific baselines}
& \multicolumn{2}{c}{Clean references} \\
\cmidrule(lr){4-7}
\cmidrule(lr){8-11}
\cmidrule(l){12-13}
Task & PPP
&
& Raw & Short & Accum. & Recon.
& Spec. & FT Spec. & QNN & Sup. JEPA
& JEPA & Spec. \\
\midrule

\multirow{3}{*}{\shortstack{Activity Rec.\\(SSv2, top-1)}}
& 0.01
& \textbf{26.6} & 3.2 & 5.9 & 4.4 & 8.6
& 0.6 & 8.5 & 4.3 & 5.2
& \multirow{3}{*}{32.9}
& \multirow{3}{*}{29.9} \\
& 0.03
& \textbf{30.2} & 7.4 & 10.6 & 8.6 & 11.6
& 1.0 & 10.5 & 5.5 & 8.4
& & \\
& 0.1
& \textbf{31.6} & 11.0 & 14.6 & 11.9 & 14.7
& 1.9 & 11.9 & 5.6 & 9.6
& & \\

\midrule
\multirow{3}{*}{\shortstack{Detection\\(VID-5, AP$_{50}$)}}
& 0.01
& \textbf{15.7} & 2.7 & 4.0 & 3.6 & 6.6
& 3.0 & 6.6 & 2.3 & 9.3
& \multirow{3}{*}{56.0}
& \multirow{3}{*}{53.4} \\
& 0.03
& \textbf{21.8} & 5.7 & 6.7 & 5.7 & 10.8
& 3.9 & 8.4 & 2.4 & 14.7
& & \\
& 0.1
& \textbf{26.3} & 9.0 & 9.9 & 8.7 & 17.8
& 5.4 & 11.1 & 2.8 & 20.5
& & \\

\midrule
\multirow{3}{*}{\shortstack{Tracking\\(LaSOT, AUC)}}
& 0.01
& \textbf{31.9} & 20.2 & 22.7 & 23.5 & 25.1
& 29.7 & 30.8 & 16.5 & 26.8
& \multirow{3}{*}{46.7}
& \multirow{3}{*}{73.1} \\
& 0.03
& \textbf{37.5} & 25.6 & 26.9 & 27.7 & 29.0
& 35.5 & 36.6 & 23.8 & 32.5
& & \\
& 0.1
& 39.0 & 29.9 & 31.3 & 30.8 & 32.8
& 38.9 & \textbf{40.2} & 29.0 & 36.4
& & \\

\bottomrule
\end{tabular}
\end{adjustbox}
\label{tab:main-k1}
\vspace{-2mm}
\end{table*}

\vspace{1mm}
\noindent
\textbf{Metrics.}
We report top-1 accuracy for activity recognition (out of 174 categories in SSv2).
We report a mean Average Precision at an intersection over union (IoU) threshold of 0.50 (mAP@50) for detection.
We report success area under the curve (AUC) for tracking from a known first-frame box for up to the first 640 frames in each clip.

\vspace{1mm}
\noindent
\textbf{Baselines.}
We compare against foundation-model and task-specific baselines.
Each uses the same evaluation datasets. 

\begin{itemize}
\item \textbf{Foundation-model baselines.}
We compare with pretrained V-JEPA~2.1~\cite{murlabadia2026vjepa21},
using the same probe architectures and labeled training sets
as PhotonJEPA.
For frozen-encoder comparisons, inputs include raw binary
frames (\textit{Raw}), averaged pairs of frames (\textit{Short}),
calibrated photon accumulation (\textit{Accum}; maximum-likelihood flux estimate over 4 frames~\cite{ingle2019highflux}), and
reconstructed intensity images.
Reconstructions come from QBP~\cite{ma2020qbp},
bit2bit~\cite{liu2024bit2bit}, QUIVER~\cite{chennuri2024quiver},
Streaming Quanta Sensors (SQS)~\cite{zhang2024streaming}, or
Probabilistic Events~\cite{sundar2026quanta}.
We retrain bit2bit, QUIVER, and SQS on our datasets to match
our substantially lower photon budgets.
For bit2bit, we train one model per dataset on its training
split, since per-clip training is impractical.
We report probe performance on bit2bit reconstructions (\textit{Recon}), which had the highest PSNR on every dataset; the supp. reports reconstruction quality for all methods and downstream results for QBP.
Finally, we train a supervised V-JEPA~2.1 (with LoRA) directly
on raw photons and task labels, using the same photon adapter
as ours but without our self-supervised photon pretraining.

\item \textbf{Task-specific baselines.}
We use TSM~\cite{lin2019tsm} for activity recognition,
Faster R-CNN~\cite{ren2015faster} for detection,
and OSTrack~\cite{ye2022joint} for tracking.
Each specialist is trained on clean grayscale frames and
evaluated on reconstructions from the best reconstruction
method per dataset (\textit{Spec}).
We also fine-tune each specialist on training-set
reconstructions from the same method (\textit{FT Spec}).
Finally, we evaluate QNN~\cite{sundar2025qnn} by incorporating
its proposed layers and sensor-integration module into each
specialist and training the resulting models end-to-end on
raw photons and labels.

\end{itemize}

\noindent
For reference, we also report frozen V-JEPA~2.1 probe and specialist performance on clean grayscale images.
All baselines and references use
a matched training budget per task. Hyperparameters are selected
only on held-out validation splits. All main results use $K=1$; other values of $K$ appear in Sec. 6 and the supp.

\subsection{Results}
\label{sec:results}

\noindent
\textbf{Simulated results.}
We show qualitative results on simulated data in \cref{fig:real_results} (rows 1-3).
Among methods evaluated on photon measurements, PhotonJEPA achieves the highest activity-recognition and detection scores at every evaluated PPP (\cref{tab:main-k1}).
Averaged across PPPs, activity-recognition accuracy reaches 29.5\%, compared with 11.6\% for the strongest baseline, frozen V-JEPA~2.1 on reconstructed images.
For detection, mean AP$_{50}$ reaches 21.3, compared with 14.8 for the strongest baseline, supervised V-JEPA~2.1.
For tracking, PhotonJEPA outperforms all foundation-model baselines at every PPP and leads the task specialists at 0.01 and 0.03 PPP, but trails OSTrack fine-tuned, by 1.2 AUC points at 0.1 PPP. Bit2bit was used for reconstruction-first approaches since it yielded the highest PSNR (see supp.).
These results show that a single frozen representation supports multiple perception tasks directly from sparse photons.

\vspace{1mm}
\noindent
\textbf{Real-world results.}
\Cref{fig:real_results} (rows 4--6) shows PhotonJEPA predictions on real SPAD captures.
We evaluate detection against 922 boxes pseudo-labeled by off-the-shelf models on clean reference images.
PhotonJEPA achieves 19.5\% AP$_{50}$, compared with 8.8\% for the reconstruction-first baseline, which applies a probe to V-JEPA~2.1 features of reconstructed images.
On 2{,}445 pseudo-labeled tracking frames, PhotonJEPA achieves 48.6\% success AUC, compared with 46.4\% for the reconstruction-first probe.
For activity recognition, the activities in our real captures fall outside SSv2's label set, so we augment probe training with simulated examples of four additional classes (people walking left or right, cars driving left or right) and retrain the probes for 178-way classification.
PhotonJEPA correctly classifies 31 of 63 real clips (49\%), compared with 17 of 63 (27\%) for the reconstruction-first probe.
These results suggest that the benefits of direct photon perception extend to real captures.

\begin{figure}[t]
\centering
\vspace{-4mm}
\includegraphics[width=0.9\columnwidth]{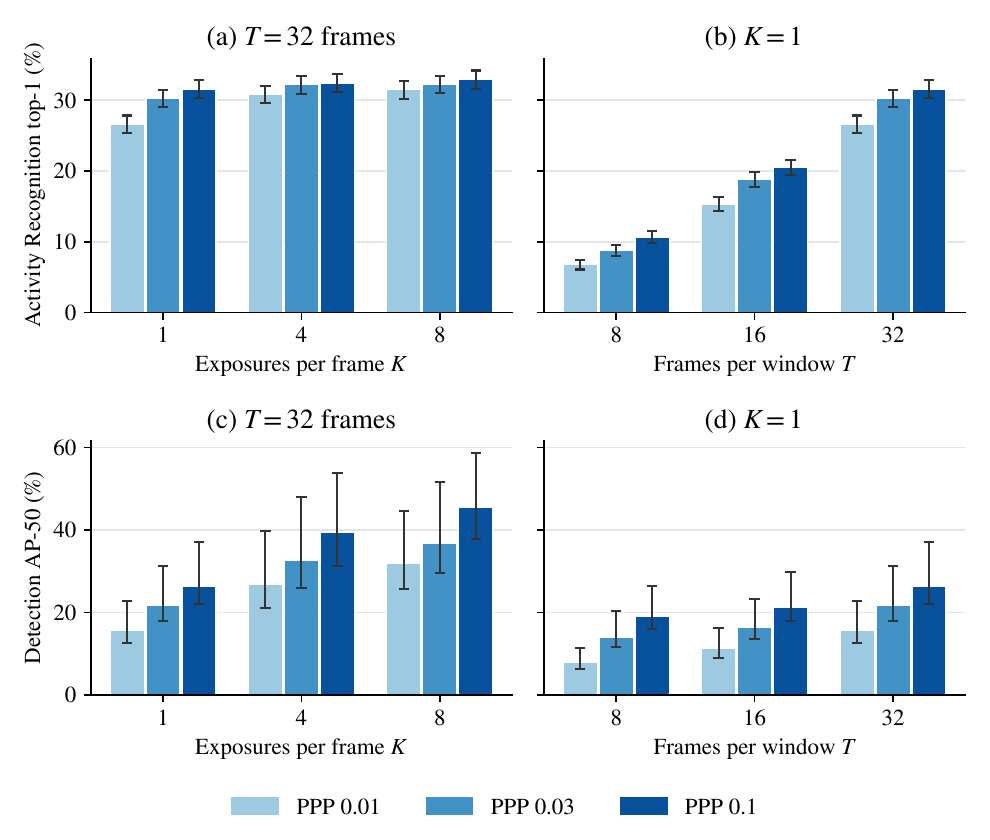}
\vspace{-4mm}
\caption{\textbf{Photons per frame vs.\ temporal extent.} Frozen-encoder performance with a refit probe for activity recognition (SSv2 top-1; a, b) and detection (VID AP$_{50}$; c, d).
(a, c)~Varying the number of exposures averaged per frame $K$ at a fixed window of $T\!=\!32$ frames; for $K\!>\!1$, the $K$ exposures are independent binary exposures of the same video frame, and $K\!=\!8$ exceeds the training range ($K\!\le\!4$).
(b, d)~Varying the window length $T$ at $K\!=\!1$, using natively shorter inputs.
Bars show PPP 0.01, 0.03, and 0.1 (light to dark); error bars are 95\% clip-bootstrap confidence intervals over 5{,}171 SSv2 clips (a, b) and 220 VID videos (c, d).}
\label{fig:k_n}
\vspace{-6mm}
\end{figure}

\vspace{-2mm}
\section{Ablations}
\label{sec:ablations}

We ablate the design of the photon adapter and the self-supervised training, then analyze what PhotonJEPA learns: whether its features follow motion and how $K$/$T$ affect accuracy. Ablations are trained for 2k instead of 16k iterations.

\vspace{1mm}
\noindent
\textbf{Photon adapter design.} We ablate each component of the photon adapter in \cref{tab:adapter_ablation}. Removing the causal 3D CNN stem, so that photon features pass directly into the spatiotemporal projection, lowers performance by 2.1 points for activity recognition, 1.7 for detection, and 1.0 for tracking. Keeping the stem but feeding it only raw photon hits, without the cumulative detection rate, causes similar drops of 1.1--1.4 points across tasks. Removing both, leaving only the projection, produces the largest drops for detection (3.4 points) and tracking (2.7 points), although activity recognition is less affected (0.7 points). We also tried photon statistics from prior non-learned methods, such as local spatiotemporal pooling~\cite{ma2020qbp,fossum2016quanta} and exponential averaging~\cite{zhang2024streaming}, but none measurably changed performance (see supp.), possibly because the CNN stem learns equivalent statistics implicitly.

\vspace{1mm}
\noindent
\textbf{Self-supervised training design.} We next ablate three components of the adaptation: the pretrained V-JEPA 2.1 weights, the JEPA loss, and the reference stream (Tab.~\ref{tab:ablations}). Pretraining is essential. Replacing V-JEPA 2.1 with a randomly initialized ViT-B~\cite{dosovitskiy2020image}, fully trained under a matched compute budget, reduces activity-recognition accuracy from 23.1\% to 5.5\% and detection AP$_{50}$ from 16.2 to 3.1, even after hyperparameter tuning. Pretrained weights alone are not sufficient, however. Freezing the encoder and training only the photon adapter to project photons into V-JEPA's feature space lowers activity recognition by 4.0 points and detection by 2.6 points, indicating that adapting the encoder, not just the input projection, improves performance. Removing the JEPA loss lowers performance on all three tasks by 1.2-2.2 points. Removing the reference stream lowers activity recognition and detection by 1.8 and 1.6 points but leaves tracking nearly unchanged. This pattern fits the role of the reference stream: aligning PhotonJEPA's features with the semantically rich features of the frozen encoder helps tasks that need semantic understanding. Even without the reference stream, \method{} beats the best baselines in \cref{tab:main-k1} on activity recognition and detection (21.3 vs.\ 10.1; 14.6 vs.\ 12.0).

\vspace{1mm}
\noindent
\textbf{How does the model use temporal context?}
We vary the number of frames per window ($T\in\{8,16,32\}$) and the number of binary exposures averaged per frame ($K\in\{1,4,8\}$), where larger $K$ adds photons per frame without lengthening the window (\cref{fig:k_n}). Activity recognition depends mainly on temporal extent: accuracy rises steeply with $T$, whereas raising $K$ at $T=32$ gives small gains that saturate quickly. This is not just a photon-count effect. At an equal budget of 32 exposures per pixel, observing 32 frames outperforms packing them into 8 frames by 16.3 points, and spreading them across all 32 frames outperforms concentrating them in the last 8 or 16 frames by 12.4 and 7.4 points (see supp.). Detection behaves differently: it benefits more from photons per frame than from longer context.

\begin{figure}[t]
\centering
\includegraphics[width=\columnwidth]{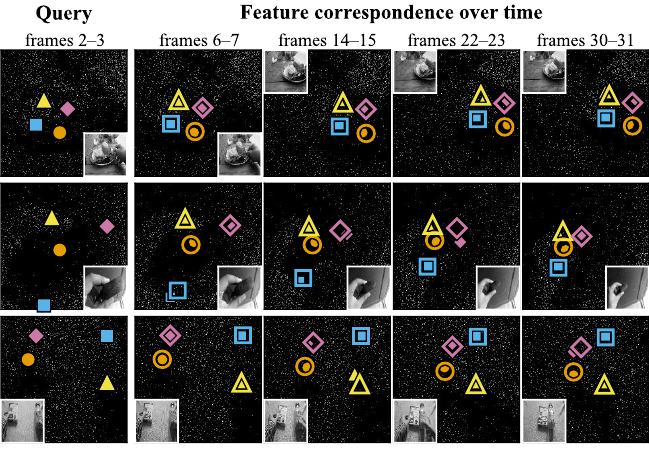}
\vspace{-8mm}
\caption{\textbf{Feature correspondence over time.} For query tokens on moving points in frames 2--3 (filled markers), we show the best-matching token in later frames by cosine similarity of PhotonJEPA features (outlined markers). Small filled markers show the ground-truth location displaced by optical flow, estimated with RAFT~\cite{teed2020raft} on clean video. Each token spans two frames. Inputs are photon frames at PPP 0.01; insets show the clean reference. Matches follow object motion despite no model correspondence supervision.}
\label{fig:correspondance_matching}
\vspace{-6mm}
\end{figure}

\vspace{1mm}
\noindent
\textbf{What does the model learn?} Conventional single-photon reconstruction aligns photons along motion~\cite{ma2020qbp}. We test whether PhotonJEPA learns something similar, using pseudo-ground-truth flow from RAFT~\cite{teed2020raft} on the clean SSv2 videos (\cref{fig:correspondance_matching}). For each query token on a moving point whose flow-displaced location falls in a different token (so the same-position token is never correct), we take the most cosine-similar of the 256 spatial tokens 4 or 8 frames later; a match is correct if it contains the flow-displaced location. Over 300 held-out clips, PhotonJEPA's matches follow the flow 15.8\%, 19.5\%, and 23.3\% of the time at PPP $=0.01$, $0.03$, and $0.1$, versus 6.5\%, 8.6\%, and 12.7\% for V-JEPA~2.1 on the same photons, 31.5\% for V-JEPA~2.1 on clean video, and 0.4\% for chance. Adaptation improves exact correspondence accuracy by
9.3-10.9 pp over the same pretrained encoder
on identical photon inputs. Within one token of the true location, PhotonJEPA reaches 61.7--67.6\%, vs. 37--49\% for V-JEPA~2.1 on photons, 47.9\% for a same-position (zero-motion) baseline, 3.5\% for chance, and 66.3\% for V-JEPA~2.1 on clean video.

\begin{table}[t]
\centering
\caption{\textbf{Ablations.} All variants are trained for 2{,}000 adaptation updates (vs.\ 16k for the main model, so absolute values are lower than in \cref{tab:main-k1}) and evaluated with a frozen encoder and refit probe at $K\!=\!1$, averaged over PPP 0.01 and 0.03. Activity: SSv2 top-1; Detection: VID AP$_{50}$; Tracking: LaSOT AUC. Random-init ViT-B: all weights trained from scratch, compute-matched. Photon-adapter variants are retrained from scratch with the same recipe.}
\vspace{-2mm}
\label{tab:ablations}
\label{tab:ssl}
\label{tab:adapter_ablation}
\footnotesize
\setlength{\tabcolsep}{3.5pt}
\begin{tabular}{@{}lccc@{}}
\toprule
Variant & Activity & Detection & Tracking \\
\midrule
Ours (full) & 23.11 & 16.24 & 33.10 \\
\midrule
w/o reference stream & 21.34 & 14.62 & 32.95 \\
w/o JEPA loss & 20.93 & 14.92 & 31.92 \\
w/o adaptation (frozen backbone) & 19.15 & 13.60 & 32.41 \\
\midrule
Random-init ViT-B, fully trained & 5.48 & 3.10 & 14.26 \\
\midrule
\multicolumn{4}{@{}l}{\textit{Photon adapter}} \\
w/o learned CNN & 21.0 & 14.5 & 32.13 \\
CNN on raw photons & 21.7 & 14.9 & 32.00 \\
Projection only & 22.4 & 12.8 & 30.36 \\
\bottomrule
\end{tabular}
\vspace{-2mm}
\end{table}

\section{Conclusion}
\label{sec:conclusion}

We presented \method, a self-supervised approach for adapting pretrained video representations to sparse single-photon measurements. A photon adapter and masked, cross-flux EMA prediction allow one shared V-JEPA~2.1 encoder to support activity recognition, detection, and tracking without intermediate image reconstruction. Across simulated and real SPAD data, \method outperforms baselines on activity recognition and detection and is competitive on tracking, and its features form motion-aligned correspondences even at 0.01 PPP. Our results motivate treating photon-limited sensing as a representation-learning problem, with task accuracy - not image fidelity - as the primary measure of success.

\section*{Acknowledgments}
This material is based upon work supported by the Air Force Office of Scientific Research under award number FA9550-23-F-0014 in the amount of \$129,600. TK is supported by the Draper Scholars Program at The Charles Stark Draper Laboratory, Inc. SS is funded by the National Science Foundation (NSF) Graduate Research Fellowship Program (Grant \#2141064). 

{\small
\bibliographystyle{ieeenat_fullname}
\bibliography{main}}

@article{ma2020qbp,
  author = {Ma, Sizhuo and Gupta, Shantanu and Ulku, Arin C. and
            Bruschini, Claudio and Charbon, Edoardo and Gupta, Mohit},
  title = {Quanta Burst Photography},
  journal = {ACM Transactions on Graphics},
  volume = {39},
  number = {4},
  year = {2020},
  doi = {10.1145/3386569.3392470},
  url = {https://wisionlab.com/project/quanta-burst-photography/}
}

@inproceedings{chennuri2024quiver,
  author = {Chennuri, Prateek and Chi, Yiheng and Jiang, Enze and
            Godaliyadda, G. M. Dilshan and Gnanasambandam, Abhiram and
            Sheikh, Hamid R. and Gyongy, Istvan and Chan, Stanley H.},
  title = {Quanta Video Restoration},
  booktitle = {European Conference on Computer Vision (ECCV)},
  pages = {152--171},
  year = {2024},
  doi = {10.1007/978-3-031-73661-2_9},
  url = {https://www.ecva.net/papers/eccv_2024/papers_ECCV/html/5655_ECCV_2024_paper.php}
}

@inproceedings{liu2024bit2bit,
  author = {Liu, Yehe and Krull, Alexander and Basevi, Hector and
            Leonardis, Ale\v{s} and Jenkins, Michael},
  title = {{bit2bit}: 1-bit Quanta Video Reconstruction via
           Self-Supervised Photon Prediction},
  booktitle = {Advances in Neural Information Processing Systems},
  volume = {37},
  pages = {88443--88485},
  year = {2024},
  url = {https://proceedings.neurips.cc/paper_files/paper/2024/hash/a128e43ed4708862aec51549b0050fc6-Abstract-Conference.html}
}

@inproceedings{garg2026gqir,
  author = {Garg, Aryan and Ma, Sizhuo and Gupta, Mohit},
  title = {{gQIR}: Generative Quanta Image Reconstruction},
  booktitle = {Proceedings of the IEEE/CVF Conference on Computer
               Vision and Pattern Recognition (CVPR)},
  pages = {19759--19770},
  year = {2026},
  url = {https://arxiv.org/abs/2602.20417}
}

@article{assran2025vjepa2,
  author = {Assran, Mahmoud and Bardes, Adrien and Fan, David and
            Garrido, Quentin and Howes, Russell and Komeili, Mojtaba and
            Muckley, Matthew and Rizvi, Ammar and Roberts, Claire and
            Sinha, Koustuv and Zholus, Artem and Arnaud, Sergio and
            Gejji, Abha and Martin, Ada and Robert Hogan, Francois and
            Dugas, Daniel and Bojanowski, Piotr and Khalidov, Vasil and
            Labatut, Patrick and Massa, Francisco and Szafraniec, Marc and
            Krishnakumar, Kapil and Li, Yong and Ma, Xiaodong and
            Chandar, Sarath and Meier, Franziska and LeCun, Yann and
            Rabbat, Michael and Ballas, Nicolas},
  title = {{V-JEPA 2}: Self-Supervised Video Models Enable
           Understanding, Prediction and Planning},
  journal = {arXiv preprint arXiv:2506.09985},
  year = {2025},
  url = {https://arxiv.org/abs/2506.09985}
}

@article{murlabadia2026vjepa21,
  author = {Mur-Labadia, Lorenzo and Muckley, Matthew and Bar, Amir and
            Assran, Mahmoud and Sinha, Koustuv and Rabbat, Michael and
            LeCun, Yann and Ballas, Nicolas and Bardes, Adrien},
  title = {{V-JEPA 2.1}: Unlocking Dense Features in
           Video Self-Supervised Learning},
  journal = {arXiv preprint arXiv:2603.14482},
  year = {2026},
  url = {https://arxiv.org/abs/2603.14482}
}

@inproceedings{gnanasambandam2020classification,
  author = {Gnanasambandam, Abhiram and Chan, Stanley H.},
  title = {Image Classification in the Dark Using Quanta Image Sensors},
  booktitle = {European Conference on Computer Vision (ECCV)},
  pages = {484--501},
  year = {2020},
  url = {https://www.ecva.net/papers/eccv_2020/papers_ECCV/html/611_ECCV_2020_paper.php}
}

@inproceedings{goyal2021photon,
  author = {Goyal, Bhavya and Gupta, Mohit},
  title = {Photon-Starved Scene Inference Using Single Photon Cameras},
  booktitle = {Proceedings of the IEEE/CVF International
               Conference on Computer Vision (ICCV)},
  pages = {2512--2521},
  year = {2021},
  url = {https://wisionlab.com/project/photon-net/}
}

@inproceedings{ma2023burst,
  author = {Ma, Sizhuo and Mos, Paul and Charbon, Edoardo and Gupta, Mohit},
  title = {Burst Vision Using Single-Photon Cameras},
  booktitle = {Proceedings of the IEEE/CVF Winter Conference
               on Applications of Computer Vision (WACV)},
  pages = {5375--5385},
  year = {2023},
  url = {https://openaccess.thecvf.com/content/WACV2023/html/Ma_Burst_Vision_Using_Single-Photon_Cameras_WACV_2023_paper.html}
}

@article{liu2026quantaflow,
  author = {Liu, Wendi and Zeng, Weichao and Ran, Weihang and
            Lu, Yujie and Zheng, Yinqiang},
  title = {Optical Flow from Photons},
  journal = {arXiv preprint arXiv:2608.00499},
  year = {2026},
  url = {https://arxiv.org/abs/2608.00499}
}

@inproceedings{sundar2025qnn,
  author = {Sundar, Varun and Zhang, Tianyi and Jungerman, Sacha and
            Gupta, Mohit},
  title = {Quanta Neural Networks: From Photons to Perception},
  booktitle = {Proceedings of the IEEE/CVF International
               Conference on Computer Vision (ICCV)},
  pages = {5091--5101},
  year = {2025},
  url = {https://openaccess.thecvf.com/content/ICCV2025/html/Sundar_Quanta_Neural_Networks_From_Photons_to_Perception_ICCV_2025_paper.html}
}

@inproceedings{caron2021dino,
  author = {Caron, Mathilde and Touvron, Hugo and Misra, Ishan and
            J{\'e}gou, Herv{\'e} and Mairal, Julien and
            Bojanowski, Piotr and Joulin, Armand},
  title = {Emerging Properties in Self-Supervised Vision Transformers},
  booktitle = {Proceedings of the IEEE/CVF International
               Conference on Computer Vision (ICCV)},
  pages = {9650--9660},
  year = {2021},
  url = {https://openaccess.thecvf.com/content/ICCV2021/html/Caron_Emerging_Properties_in_Self-Supervised_Vision_Transformers_ICCV_2021_paper.html}
}

@inproceedings{he2022mae,
  author = {He, Kaiming and Chen, Xinlei and Xie, Saining and
            Li, Yanghao and Doll{\'a}r, Piotr and Girshick, Ross},
  title = {Masked Autoencoders Are Scalable Vision Learners},
  booktitle = {Proceedings of the IEEE/CVF Conference on
               Computer Vision and Pattern Recognition (CVPR)},
  pages = {16000--16009},
  year = {2022},
  url = {https://openaccess.thecvf.com/content/CVPR2022/html/He_Masked_Autoencoders_Are_Scalable_Vision_Learners_CVPR_2022_paper.html}
}

@inproceedings{tong2022videomae,
  author = {Tong, Zhan and Song, Yibing and Wang, Jue and Wang, Limin},
  title = {{VideoMAE}: Masked Autoencoders Are Data-Efficient Learners
           for Self-Supervised Video Pre-Training},
  booktitle = {Advances in Neural Information Processing Systems},
  volume = {35},
  pages = {10078--10093},
  year = {2022},
  url = {https://papers.nips.cc/paper_files/paper/2022/hash/416f9cb3276121c42eebb86352a4354a-Abstract-Conference.html}
}

@inproceedings{girdhar2023imagebind,
  author = {Girdhar, Rohit and El-Nouby, Alaaeldin and Liu, Zhuang and
            Singh, Mannat and Alwala, Kalyan Vasudev and
            Joulin, Armand and Misra, Ishan},
  title = {{ImageBind}: One Embedding Space To Bind Them All},
  booktitle = {Proceedings of the IEEE/CVF Conference on
               Computer Vision and Pattern Recognition (CVPR)},
  pages = {15180--15190},
  year = {2023},
  url = {https://openaccess.thecvf.com/content/CVPR2023/html/Girdhar_ImageBind_One_Embedding_Space_To_Bind_Them_All_CVPR_2023_paper.html}
}

@inproceedings{klenk2024mem,
  author = {Klenk, Simon and Bonello, David and Koestler, Lukas and
            Araslanov, Nikita and Cremers, Daniel},
  title = {Masked Event Modeling: Self-Supervised Pretraining
           for Event Cameras},
  booktitle = {Proceedings of the IEEE/CVF Winter Conference
               on Applications of Computer Vision (WACV)},
  pages = {2378--2388},
  year = {2024},
  url = {https://openaccess.thecvf.com/content/WACV2024/html/Klenk_Masked_Event_Modeling_Self-Supervised_Pretraining_for_Event_Cameras_WACV_2024_paper.html}
}

@article{wu2023eventclip,
  author = {Wu, Ziyi and Liu, Xudong and Gilitschenski, Igor},
  title = {{EventCLIP}: Adapting {CLIP} for Event-based Object Recognition},
  journal = {arXiv preprint arXiv:2306.06354},
  year = {2023},
  url = {https://arxiv.org/abs/2306.06354}
}

@inproceedings{sundar2024generalized,
  title={Generalized event cameras},
  author={Sundar, Varun and Dutson, Matthew and Ardelean, Andrei and Bruschini, Claudio and Charbon, Edoardo and Gupta, Mohit},
  booktitle={2024 IEEE/CVF Conference on Computer Vision and Pattern Recognition (CVPR)},
  pages={25007--25017},
  year={2024},
  organization={IEEE}
}

@article{sundar2026quanta,
  title={Quanta Perception as Probabilistic Events},
  author={Sundar, Varun and Thodima, Pavan and Jungerman, Sacha and Gupta, Mohit},
  journal={arXiv preprint arXiv:2608.27584},
  year={2026}
}

@inproceedings{seets2021motion,
  title={Motion adaptive deblurring with single-photon cameras},
  author={Seets, Trevor and Ingle, Atul and Laurenzis, Martin and Velten, Andreas},
  booktitle={2021 IEEE Winter Conference on Applications of Computer Vision (WACV)},
  pages={1944--1953},
  year={2021},
  organization={IEEE}
}

@article{zhang2024streaming,
  title={Streaming quanta sensors for online, high-performance imaging and vision},
  author={Zhang, Tianyi and Dutson, Matthew and Boominathan, Vivek and Gupta, Mohit and Veeraraghavan, Ashok},
  journal={IEEE Transactions on Pattern Analysis and Machine Intelligence},
  volume={47},
  number={3},
  pages={1564--1577},
  year={2024},
  publisher={IEEE}
}

@article{fossum2016quanta,
  title={The quanta image sensor: Every photon counts},
  author={Fossum, Eric R and Ma, Jiaju and Masoodian, Saleh and Anzagira, Leo and Zizza, Rachel},
  journal={Sensors},
  volume={16},
  number={8},
  pages={1260},
  year={2016},
  publisher={MDPI}
}

@article{russakovsky2015imagenet,
  title={Imagenet large scale visual recognition challenge},
  author={Russakovsky, Olga and Deng, Jia and Su, Hao and Krause, Jonathan and Satheesh, Sanjeev and Ma, Sean and Huang, Zhiheng and Karpathy, Andrej and Khosla, Aditya and Bernstein, Michael and others},
  journal={International journal of computer vision},
  volume={115},
  number={3},
  pages={211--252},
  year={2015},
  publisher={Springer}
}

@inproceedings{goyal2017something,
  title={The “something something” video database for learning and evaluating visual common sense},
  author={Goyal, Raghav and Kahou, Samira Ebrahimi and Michalski, Vincent and Materzynska, Joanna and Westphal, Susanne and Kim, Heuna and Haenel, Valentin and Fruend, Ingo and Yianilos, Peter and Mueller-Freitag, Moritz and others},
  booktitle={2017 IEEE international conference on computer vision (ICCV)},
  pages={5843--5851},
  year={2017},
  organization={IEEE}
}

@inproceedings{jungerman2026visionsim,
  title        = {Vision{SIM}: Beyond Idealized Sensors {\textemdash} A Multi-Modal Simulator for Robot Perception},
  author       = {Jungerman, Sacha and Sadekar, Kaustubh and Gump, Avery and Narayanan, Sriram and Gupta, Shantanu and Deka, Bhuyashi and Narasimhan, Srinivasa and Ingle, Atul and Gupta, Mohit},
  booktitle    = {10th Annual Conference on Robot Learning},
  url          = {https://github.com/WISION-Lab/visionsim},
  year         = {2026}
}

@article{kay2017kinetics,
  title={The kinetics human action video dataset},
  author={Kay, Will and Carreira, Joao and Simonyan, Karen and Zhang, Brian and Hillier, Chloe and Vijayanarasimhan, Sudheendra and Viola, Fabio and Green, Tim and Back, Trevor and Natsev, Paul and others},
  journal={arXiv preprint arXiv:1705.06950},
  year={2017}
}

@article{fan2021lasot,
  title={Lasot: A high-quality large-scale single object tracking benchmark},
  author={Fan, Heng and Bai, Hexin and Lin, Liting and Yang, Fan and Chu, Peng and Deng, Ge and Yu, Sijia and Harshit and Huang, Mingzhen and Liu, Juehuan and others},
  journal={International journal of computer vision},
  volume={129},
  number={2},
  pages={439--461},
  year={2021},
  publisher={Springer}
}

@inproceedings{girshick2015fast,
  title={Fast r-cnn},
  author={Girshick, Ross},
  booktitle={Proceedings of the IEEE international conference on computer vision},
  pages={1440--1448},
  year={2015}
}

@article{hu2021lora,
  title={Lora: Low-rank adaptation of large language models},
  author={Hu, Edward J and Shen, Yelong and Wallis, Phillip and Allen-Zhu, Zeyuan and Li, Yuanzhi and Wang, Shean and Wang, Lu and Chen, Weizhu},
  journal={arXiv preprint arXiv:2106.09685},
  year={2021}
}

@inproceedings{ingle2019highflux,
  title = {High Flux Passive Imaging with Single-Photon Sensors},
  author = {Ingle, Atul and Velten, Andreas and Gupta, Mohit},
  booktitle = {Proceedings of the IEEE/CVF Conference on
               Computer Vision and Pattern Recognition (CVPR)},
  pages = {6760--6769},
  year = {2019},
  doi = {10.1109/CVPR.2019.00692}
}

@inproceedings{ingle2021interphoton,
  title = {Passive Inter-Photon Imaging},
  author = {Ingle, Atul and Seets, Trevor and
            Buttafava, Mauro and Gupta, Shantanu and
            Tosi, Alberto and Gupta, Mohit and Velten, Andreas},
  booktitle = {Proceedings of the IEEE/CVF Conference
               on Computer Vision and Pattern Recognition (CVPR)},
  pages = {8585--8595},
  year = {2021}
}

@inproceedings{wei2023ultrawideband,
  title = {Passive Ultra-Wideband Single-Photon Imaging},
  author = {Wei, Mian and Nousias, Sotiris and
            Gulve, Rahul and Lindell, David B. and
            Kutulakos, Kiriakos N.},
  booktitle = {Proceedings of the IEEE/CVF International
               Conference on Computer Vision (ICCV)},
  pages = {8135--8146},
  year = {2023}
}

@inproceedings{yan2026spatiotemporal,
  title = {Spatiotemporal Flux Probing for
           Single-Photon Videography},
  author = {Yan, Jerry and Forlivesi, Matteo and
            Tan, Bowen and Xie, Andrew and
            Somasundaram, Siddharth and Nousias, Sotiris},
  booktitle = {European Conference on Computer Vision (ECCV)},
  pages = {136--154},
  year = {2026},
  doi = {10.1007/978-3-032-37020-4_8}
}

@inproceedings{xie2026interphotonlimited,
  title = {Inter-Photon-Limited Videography},
  author = {Xie, Andrew and Du, Dongyu and
            Nousias, Sotiris and Lindell, David B. and
            Kutulakos, Kiriakos N.},
  booktitle = {Proceedings of the IEEE/CVF Conference
               on Computer Vision and Pattern Recognition (CVPR)},
  pages = {34006--34015},
  year = {2026}
}

@inproceedings{sundar2023sodacam,
  title = {{SoDaCam}: Software-defined Cameras
           via Single-Photon Imaging},
  author = {Sundar, Varun and Ardelean, Andrei and
            Swedish, Tristan and Bruschini, Claudio and
            Charbon, Edoardo and Gupta, Mohit},
  booktitle = {Proceedings of the IEEE/CVF International
               Conference on Computer Vision (ICCV)},
  pages = {8165--8176},
  year = {2023}
}

@misc{chennuri2025qudi,
  title = {Quanta Diffusion},
  author = {Chennuri, Prateek and Fu, Dongdong and
            Chan, Stanley H.},
  year = {2025},
  eprint = {2506.06945},
  archivePrefix = {arXiv}
}

@misc{lee2026manyworlds,
  title = {One Photon, Many Worlds: Posteriors
           and Predictions with Single-Photon Cameras},
  author = {Lee, Haejoon and Gupta, Mohit and
            Bhagavatula, Vijayakumar and
            Sankaranarayanan, Aswin C.},
  year = {2026},
  eprint = {2610.02675},
  archivePrefix = {arXiv}
}

@inproceedings{gupta2023eulerian,
  title = {Eulerian Single-Photon Vision},
  author = {Gupta, Shantanu and Gupta, Mohit},
  booktitle = {Proceedings of the IEEE/CVF International
               Conference on Computer Vision (ICCV)},
  pages = {10465--10476},
  year = {2023}
}

@article{jungerman2026radiance,
  title = {Radiance Fields from Photons},
  author = {Jungerman, Sacha and Garg, Aryan and Gupta, Mohit},
  journal = {ACM Transactions on Graphics},
  volume = {45},
  number = {1},
  articleno = {11},
  year = {2025},
  note = {Issue date: February 2026},
  doi = {10.1145/3770578}
}

@inproceedings{lin2019tsm,
  title={Tsm: Temporal shift module for efficient video understanding},
  author={Lin, Ji and Gan, Chuang and Han, Song},
  booktitle={Proceedings of the IEEE/CVF international conference on computer vision},
  pages={7083--7093},
  year={2019}
}

@inproceedings{ren2015faster,
  title     = {Faster {R-CNN}: Towards Real-Time Object Detection with Region Proposal Networks},
  author    = {Ren, Shaoqing and He, Kaiming and Girshick, Ross and Sun, Jian},
  booktitle = {Advances in Neural Information Processing Systems},
  volume    = {28},
  pages     = {91--99},
  year      = {2015}
}

@inproceedings{ye2022joint,
  title={Joint feature learning and relation modeling for tracking: A one-stream framework},
  author={Ye, Botao and Chang, Hong and Ma, Bingpeng and Shan, Shiguang and Chen, Xilin},
  booktitle={European conference on computer vision},
  pages={341--357},
  year={2022},
  organization={Springer}
}

@inproceedings{teed2020raft,
  title={Raft: Recurrent all-pairs field transforms for optical flow},
  author={Teed, Zachary and Deng, Jia},
  booktitle={European conference on computer vision},
  pages={402--419},
  year={2020},
  organization={Springer}
}

@article{dosovitskiy2020image,
  title={An image is worth 16x16 words: Transformers for image recognition at scale},
  author={Dosovitskiy, Alexey},
  journal={arXiv preprint arXiv:2010.11929},
  year={2020}
}

@inproceedings{liu2024gdino,
  title     = {{Grounding DINO}: Marrying {DINO} with Grounded Pre-Training for Open-Set Object Detection},
  author    = {Liu, Shilong and Zeng, Zhaoyang and Ren, Tianhe and Li, Feng and Zhang, Hao and Yang, Jie and Jiang, Qing and Li, Chunyuan and Yang, Jianwei and Su, Hang and Zhu, Jun and Zhang, Lei},
  booktitle = {European Conference on Computer Vision (ECCV)},
  year      = {2024}
}

@inproceedings{minderer2023owlv2,
  title     = {Scaling Open-Vocabulary Object Detection},
  author    = {Minderer, Matthias and Gritsenko, Alexey and Houlsby, Neil},
  booktitle = {Advances in Neural Information Processing Systems},
  year      = {2023}
}

@inproceedings{roy2007effective,
  title     = {The Effective Rank: A Measure of Effective Dimensionality},
  author    = {Roy, Olivier and Vetterli, Martin},
  booktitle = {European Signal Processing Conference (EUSIPCO)},
  pages     = {606--610},
  year      = {2007}
}

@inproceedings{sun2022dancetrack,
  title     = {{DanceTrack}: Multi-Object Tracking in Uniform Appearance and Diverse Motion},
  author    = {Sun, Peize and Cao, Jinkun and Jiang, Yi and Yuan, Zehuan and Bai, Song and Kitani, Kris and Luo, Ping},
  booktitle = {Proceedings of the IEEE/CVF Conference on Computer Vision and Pattern Recognition (CVPR)},
  pages     = {20993--21002},
  year      = {2022}
}

@article{wen2020uadetrac,
  title     = {{UA-DETRAC}: A New Benchmark and Protocol for Multi-Object Detection and Tracking},
  author    = {Wen, Longyin and Du, Dawei and Cai, Zhaowei and Lei, Zhen and Chang, Ming-Ching and Qi, Honggang and Lim, Jongwoo and Yang, Ming-Hsuan and Lyu, Siwei},
  journal   = {Computer Vision and Image Understanding},
  volume    = {193},
  pages     = {102907},
  year      = {2020}
}

@article{yang2012bits,
  title     = {Bits from Photons: Oversampled Image Acquisition Using Binary {Poisson} Statistics},
  author    = {Yang, Feng and Lu, Yue M. and Sbaiz, Luciano and Vetterli, Martin},
  journal   = {IEEE Transactions on Image Processing},
  volume    = {21},
  number    = {4},
  pages     = {1421--1436},
  year      = {2012}
}

@article{zhou2019objects,
  title     = {Objects as Points},
  author    = {Zhou, Xingyi and Wang, Dequan and Kr{\"a}henb{\"u}hl, Philipp},
  journal   = {arXiv preprint arXiv:1904.07850},
  year      = {2019}
}

@article{zhu2022visdrone,
  title     = {Detection and Tracking Meet Drones Challenge},
  author    = {Zhu, Pengfei and Wen, Longyin and Du, Dawei and Bian, Xiao and Fan, Heng and Hu, Qinghua and Ling, Haibin},
  journal   = {IEEE Transactions on Pattern Analysis and Machine Intelligence},
  volume    = {44},
  number    = {11},
  pages     = {7380--7399},
  year      = {2022}
}

\DeclareRobustCommand{\revred}[1]{{\color{red}#1}}
 
\clearpage
\maketitlesupplementary
\setcounter{section}{0}
\renewcommand{\thesection}{\Alph{section}}
\renewcommand{\theHsection}{supp.\Alph{section}}
 
\addtocontents{toc}{\protect\contentsline {section}{SUPPSTART}{}{}}
\newif\ifinsupp
\insuppfalse
\begingroup
\makeatletter
\let\clearpage\relax
\renewcommand{\contentsname}{}
\setcounter{tocdepth}{2}
\let\oldcontentsline\contentsline
\renewcommand{\contentsline}[4]{%
  \def\temp{#2}%
  \def\marker{SUPPSTART}%
  \ifx\temp\marker
    \insupptrue
  \else
    \ifinsupp
      \oldcontentsline{#1}{#2}{#3}{#4}%
    \fi
  \fi
}%
\vspace{0.5em}
\noindent{\large\bfseries Contents}
\vspace{-2.5em}
\renewcommand*\l@section[2]{%
  \ifnum \c@tocdepth >\z@
    \addpenalty\@secpenalty
    \addvspace{-0.35em \@plus\p@}%
    \setlength\@tempdima{1.5em}%
    \begingroup
      \parindent \z@
      \rightskip \@pnumwidth
      \parfillskip -\@pnumwidth
      \leavevmode \bfseries
      \advance\leftskip\@tempdima
      \hskip -\leftskip
      #1\nobreak\hfil
      \nobreak\hb@xt@\@pnumwidth{\hss #2}\par
    \endgroup
  \fi
}
\tableofcontents
\makeatother
\endgroup
 
\begin{figure*}[t]\centering
\includegraphics[width=\textwidth]{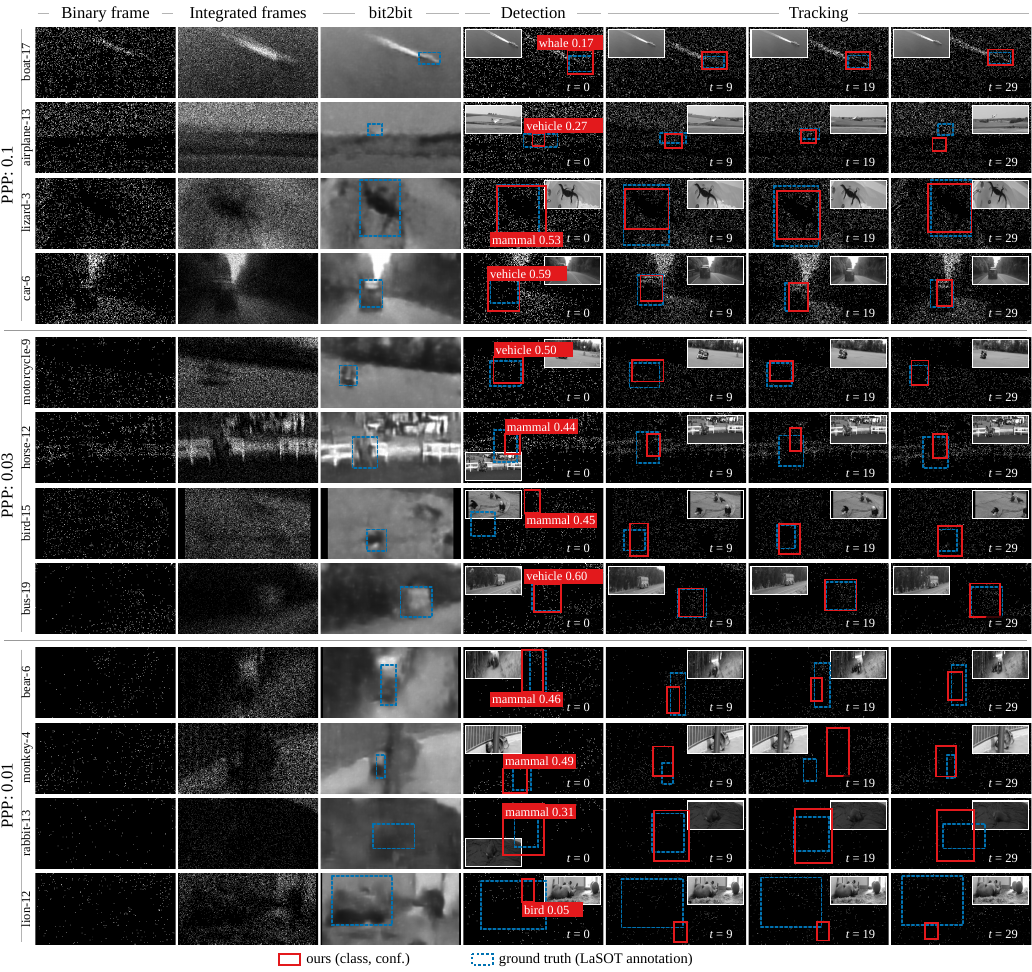}
\caption{\textbf{Additional simulated results} (LaSOT, $K{=}1$).
Each row shows the window's final binary frame; the integrated frames, which sum the window's 32 binary frames and show motion blur; bit2bit's reconstruction of the same photons at the final frame, with the ground-truth box dashed; and detection and tracking overlays drawn as in Fig.~3 of the main paper. As there, tracking is initialized here from the detector's prediction, whereas quantitative results use the ground-truth first-frame box. Insets show the clean frame. The final row shows a failure case.}
\vspace{-4mm}
\label{fig:qual}\end{figure*}
 
\begin{figure*}[t]\centering
\includegraphics[width=\textwidth]{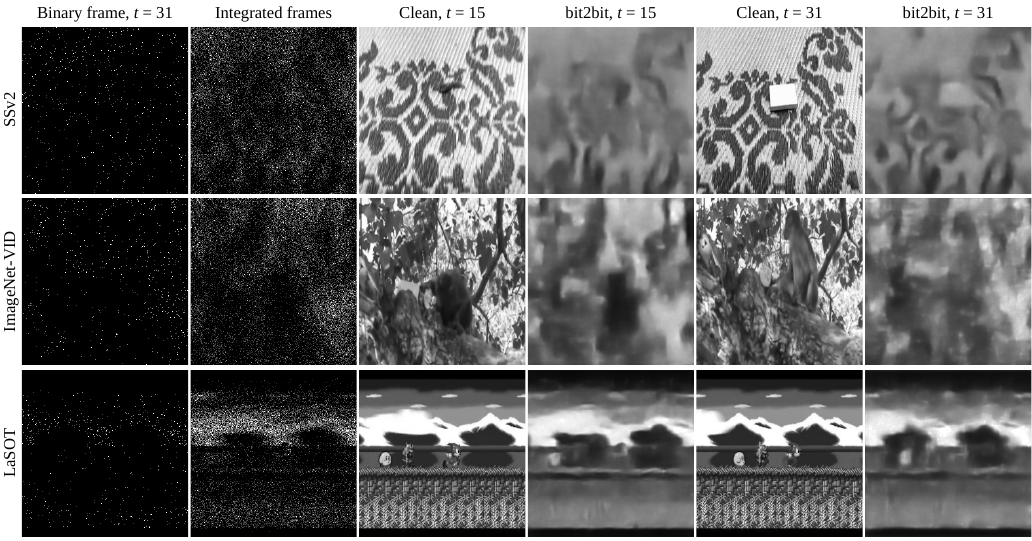}
\caption{\textbf{Example reconstructions with existing methods} (PPP 0.01, $K{=}1$, reconstructions from bit2bit). bit2bit has the highest PSNR of the reconstruction methods we evaluated (\cref{tab:psnr}), but dynamic parts of the scene can still show significant motion blur.}
\label{fig:blur}
\vspace{-4mm}
\label{fig:motion}\end{figure*}
 
\vspace{2mm}
Unless stated otherwise, results use $K{=}1$, $T{=}32$, and a frozen encoder.
 
\section{Implementation details}
\label{sec:impl}
 
\paragraph{Encoder.}
We use the ViT-L/16 V-JEPA~2.1 encoder, which has 24 transformer
blocks and embedding dimension $d=1024$. The pretrained backbone
weights are frozen, and rank-8 LoRA updates with scaling
$\alpha=16$ are applied to the query, key, value, attention-output,
and MLP projections in every block. The masked-feature predictor
has four transformer blocks, width 384, and six attention heads.
 
\paragraph{Photon adapter.}
The photon adapter receives the three per-pixel quantities defined
in the main text: masked binary detections, cumulative detection
rate, and measurement validity. Its tokenizer consists of a causal
residual 3D convolutional stem followed by a learned
$2\times16\times16$ spatiotemporal projection.
The stem has width 32 and one residual block, with a causal receptive field spanning six temporal input
frames (each formed from $K$ binary exposures).
Group normalization is applied independently to each input
frame. The projection is initialized from the grayscale-collapsed
pretrained RGB patch embedding, with the pretrained input
normalization folded into its weights; the stem's final convolution
is initialized to zero. The stem and projection are optimized jointly
during adaptation.
 
\paragraph{Training views and masking.}
Training uses 32-frame windows at $256\times256$ resolution.
As described in the main paper, the student
photon budget is sampled from
$\{0.005,0.01,0.03,0.1,0.3\}$ PPP, and the teacher uses an
independent capture at 0.3 PPP. Exposure-grouping factors are drawn
from $\{1,2,4\}$. For grouped inputs ($K>1$), each frame is the
average of its $K$ binary exposures (main paper, Sec.~4), computed
with a small $\varepsilon$ for numerical stability:
\[
    a_{t,u} =
    \frac{k_{t,u}+\varepsilon}{K+2\varepsilon},
    \qquad \varepsilon=10^{-3},
\]
where $k_{t,u}$ is the number of detections among the $K$ exposures
at pixel $u$ of frame $t$.
For $K=1$, the binary measurements are used directly.
 
Half of the student token grid is masked, using nonoverlapping
$2\times4\times4$ token blocks. The
measurements are masked before computing adapter statistics, and
only visible tokens are passed to the student encoder. Teacher targets
are normalized across feature channels. EMA updates average the
student's effective encoder weights, including the LoRA contribution.
 
\paragraph{Training schedule and optimization.}
Our model is trained for 16,000 iterations, not including V-JEPA~2.1
pretraining. We use AdamW with betas $(0.9,0.999)$ and weight decay 0.05. The
learning rates are $3\times10^{-4}$ for the photon adapter and
predictor and $10^{-4}$ for the LoRA updates. Training uses a
100-update warm-up followed by cosine decay, gradient-norm clipping
at 1.0, and mixed-precision arithmetic. The photon teacher's EMA
momentum follows a cosine schedule from 0.99 to 1.0. We train on four L40S GPUs.
 
\paragraph{Reference stream.}
The reference loss is applied to 8 of
the 32 clips in each update. For each input timestamp, we simulate
64 independent exposures at 0.3 PPP of the same underlying scene
state. From the number of detections $k^{\mathrm{ref}}_{t,u}$ among
these 64 exposures at pixel $u$ of frame $t$, we estimate the
per-exposure rate as
\[
    \hat{\lambda}_{t,u}
    =
    -\log\left(1-\frac{k^{\mathrm{ref}}_{t,u}+0.5}{65}\right).
\]
We normalize each frame's estimate to mean 0.18, clip it to $[0,1]$,
apply the sRGB transfer function, replicate it across three channels,
and use the pretrained encoder's standard input normalization. The
reference input is thus computed from its own simulated photon
measurements rather than from clean frames.
 
The reference-loss weight is $\lambda_{\mathrm{ref}}=0.0342$.
It was calibrated before training to target a reference-to-photon-loss
gradient-norm ratio of 0.1 and then held fixed.
 
\paragraph{Task probes.}
The encoder and photon adapter are frozen when fitting task probes.
The activity probe uses one learned pooling query and 16 attention
heads; it is trained with AdamW at learning rate $5\times10^{-4}$,
batch size 32, for 40 epochs. The detection head has width 256, four
dilated blocks, and a five-class CenterNet-style
output~\cite{zhou2019objects} for the simulated VID evaluation
(the real-world detection heads are described in \cref{sec:rw}); it
is trained with focal loss and AdamW at learning rate
$3\times10^{-4}$, batch size 64, for 8,000 steps. The tracking head
is a width-256, two-block template-conditioned transformer trained
for 8,000 steps at batch size 64. Its decoder
combines the predicted heatmap $h$ with a Hanning window $g$ centered
on the previous step's predicted box center (the ground-truth center
at the first step), giving the full-frame score map
$(1-w)\,\sigma(h)+w\,g$ on the $16\times16$ token grid, with
$w=0.25$.
 
\paragraph{Simulated detection scoring.}
We split each ImageNet-VID video into consecutive,
non-overlapping 32-frame windows and score every fourth frame
(frames $3, 7, \ldots, 31$ of each window), giving 3,403 target frames
in 220 videos. For each target, the head reads the token grid of the
two-frame step that contains it; we decode the CenterNet heatmap with
a $3\times3$ peak filter and keep the top 100 detections. AP$_{50}$ is
the macro average over the five classes with COCO-style matching, and
invalid output counts as no detections.

\section{Baselines}

\begin{itemize}
  \item \textbf{Raw} (frozen V-JEPA~2.1 + probe): the pretrained encoder is frozen and fed the raw binary photon frames; only the task probe is trained. Probe architecture, labeled data and budget match PhotonJEPA. As for PhotonJEPA, a separate probe is trained for each PPP (0.01, 0.03, 0.1) and evaluated at the same PPP, and the training step is selected on held-out validation only. At $K{=}1$, each clip has 32 binary frames; for $K{>}1$, each frame averages $K$ independent binary exposures, and the probe is refit.
  \item \textbf{Short} (frozen V-JEPA~2.1 + probe): as Raw, but each input frame is the average of two consecutive binary frames.
  \item \textbf{Accum} (frozen V-JEPA~2.1 + probe): as Raw, but each input frame is a calibrated maximum-likelihood flux estimate over 4 binary frames~\cite{ingle2019highflux}.
  \item \textbf{Recon} (frozen V-JEPA~2.1 + probe): the frozen encoder is fed intensity images reconstructed from the photons; only the probe is trained. Candidates are QBP, bit2bit, QUIVER, SQS and Probabilistic Events. The learned methods are adapted to our photon budgets: one bit2bit model is trained per dataset on its training split, and QUIVER and SQS are fine-tuned from their released weights. We use bit2bit for every dataset. bit2bit has slightly higher PSNR and QUIVER higher SSIM (\cref{tab:psnr}). 
  \item \textbf{Spec} (task specialist): TSM (activity), Faster R-CNN (detection) or OSTrack (tracking), trained on clean grayscale frames and evaluated on bit2bit reconstructions of the test set.
  \item \textbf{FT Spec} (fine-tuned specialist): the same specialists, fine-tuned on bit2bit reconstructions of the training set, then evaluated on bit2bit reconstructions of the test set.
  \item \textbf{QNN}: each specialist augmented with QNN's layers and sensor-integration module~\cite{sundar2025qnn}, trained end-to-end on raw photons and task labels with the authors' recipe (Adam, learning rate $10^{-5}$) and a learning-rate refit ($10^{-4}$) on SSv2 and VID. The integrator hazard is $\gamma{=}10^{-4}$ at evaluation; during training $\gamma$ is sampled log-uniformly from $[8{\times}10^{-5}, 10^{-3}]$. A sweep of $\gamma \in [10^{-4}, 0.3]$ gave no improvement. Tuned variants (memory initialization, pre-normalization, per-frame auto-exposure) did not help either. 
  \item \textbf{Sup.\ JEPA} (supervised V-JEPA~2.1): V-JEPA~2.1 fine-tuned with LoRA directly on raw photons and task labels, using the same photon adapter as PhotonJEPA but without our self-supervised photon pretraining.
  \item \textbf{Clean references}: frozen V-JEPA~2.1 + probe, and each specialist, trained and evaluated on clean grayscale frames.
\end{itemize}
 
\paragraph{Baseline training.}
All frozen-encoder rows, including V-JEPA~2.1 on raw photons,
on accumulations, and on every reconstruction, use the same task
heads and probe schedules as PhotonJEPA. The supervised baselines
(supervised JEPA, QNN, and the fine-tuned OSTrack) are trained for 20
passes over the SSv2 training set, 12 passes over the VID training
set, or 10,000 updates of 16 template--search pairs on LaSOT,
depending on the task; QNN on LaSOT instead uses 5k updates of 32
pairs with Adam at learning rate $10^{-5}$. Training of the
reconstruction methods is described in \cref{sec:recon}.

\section{Reconstruction selection}
\label{sec:recon}
 
We use bit2bit \cite{liu2024bit2bit} for all reconstruction-based results because it yielded the highest PSNR on every dataset (\cref{tab:psnr}); QUIVER \cite{chennuri2024quiver} is close behind and has slightly higher SSIM. Released reconstruction methods did not transfer to our photon regime, so, as stated in the main paper, we retrained the learned methods on our data. bit2bit is self-supervised and designed to be trained on the target data; we trained one model per dataset from scratch on that dataset's training clips, for about 4.9k updates. We retrained QUIVER and SQS \cite{zhang2024streaming} starting from their released weights, for 4k updates each on our unlabeled photon-adaptation training set. Zero-shot, both fail: QUIVER was trained with 13--130$\times$ more photons per input frame, and SQS expects much longer binary streams than our 32-frame windows. No reconstruction method saw evaluation clips. Among the non-learned reconstruction techniques, Short averages pairs of binary frames, Accum.\ is the maximum-likelihood flux estimate over 4 frames \cite{ingle2019highflux} with a per-dataset calibration constant fit on training data, and Probabilistic Events \cite{sundar2026quanta} uses its released settings. For QBP \cite{ma2020qbp}, we chose the output frame count $n^\star \in \{4, 8, 16\}$ per dataset by PSNR on a held-out, training-side selection set, with SSIM breaking near-ties ($n^\star{=}16/16/8$ for SSv2/VID/LaSOT).
 
\begin{table}[t]\centering\scriptsize\setlength{\tabcolsep}{4pt}
\begin{tabular}{@{}lccc@{}}\toprule
Method & SSv2 & VID & LaSOT \\\midrule
Short & 7.21 (.044) & 6.10 (.027) & 6.80 (.020) \\
Accum. & 7.17 (.044) & 6.34 (.031) & 6.85 (.025) \\
QBP ($n^\star$) & 10.29 (.062) & 9.51 (.047) & 10.02 (.042) \\
Prob.\ Events & 8.11 (.049) & 7.43 (.045) & 7.97 (.037) \\
SQS & 17.78 (.625) & 17.24 (.492) & 18.53 (.603) \\
bit2bit & \textbf{19.90} (.643) & \textbf{18.91} (.501) & \textbf{19.73} (.609) \\
QUIVER & 19.05 (\textbf{.659}) & 18.09 (\textbf{.520}) & 19.12 (\textbf{.622}) \\\bottomrule
\end{tabular}
\caption{\textbf{Reconstruction PSNR in dB (SSIM)}, $K{=}1$, mean over PPP 0.01/0.03/0.1. For QBP, $n^\star$ is the number of images reconstructed from the 32 input frames: 16 for SSv2 and VID, and 8 for LaSOT. bit2bit has the highest PSNR on every dataset; QUIVER is within 0.9\,dB and has slightly higher SSIM. Bold: best PSNR and best SSIM per dataset.}
\label{tab:psnr}\end{table}
 
\section{Additional results and ablations}
\subsection{All results for $K\in\{1,4,8\}$}
\label{sec:main}
 
We extend our results from the main paper to $K=4$ and $K=8$; all results are reported in \cref{tab:main}.
 
\paragraph{Tracking protocols.}
OSTrack \cite{ye2022joint} is a complete ViT-B tracker pre-trained for
single-object tracking, and here it is fine-tuned end to end on
reconstructions. \cref{tab:main} reports it under its standard
protocol: at every frame, it crops a search region around its
previous box, applies its own Hanning window centered on that crop,
and outputs one box per frame. PhotonJEPA instead uses a frozen
encoder with a lightweight tracking head. Its template is the
first frame with its ground-truth box and is never updated. Each
sequence (frames 0--639 of 70 LaSOT sequences) is processed as
consecutive 32-frame windows of 16 two-frame steps, and the head
predicts one box per step, held for both frames, in one continuous
track over all 320 steps. The head searches the full $256\times256$
frame without cropping, at the resolution of the $16\times16$ token
grid (16-pixel cells). Its locality prior is soft: the Hanning window
in its decoder, centered on the previous step's predicted box
(\cref{sec:impl}), reweights the full-frame score map rather than
discarding everything outside a crop. Success AUC is computed with
frame 0 set to the ground truth. The clean-frame references in
\cref{tab:main} suggest that much of the tracking gap comes from the
head rather than the features: on clean frames, the frozen
V-JEPA~2.1 probe reaches 46.7 AUC, versus 73.1 for OSTrack.
 
\paragraph{Results at higher $K$.}
On activity recognition, PhotonJEPA has the highest score among
photon-input methods at every evaluated $K$ and PPP. On detection,
it leads at $K\leq4$ and at $K=8$, PPP 0.1; at $K=8$, supervised JEPA
is higher at PPP 0.01 and 0.03 (33.2/37.8 vs.\ 31.8/36.7). On
tracking, PhotonJEPA leads at $K=1$ for PPP 0.01 and 0.03 and at
$K=4$ for PPP 0.01; elsewhere, OSTrack applied to bit2bit
reconstructions, frozen or fine-tuned, is higher. At $K\geq4$,
PhotonJEPA's tracking AUC exceeds the clean-frame V-JEPA~2.1
reference in five of six settings (up to 52.0 vs.\ 46.7), and at
$K=8$, PPP 0.1, its activity accuracy equals the clean-frame
reference (32.9). These references apply the unadapted encoder to
clean frames, whereas PhotonJEPA's adaptation data include SSv2 and
LaSOT training clips (main paper, Sec.~5.1), so they are not upper
bounds for PhotonJEPA.
 
\begin{table*}[t]\centering\scriptsize\setlength{\tabcolsep}{4.2pt}
\begin{tabular}{@{}l ccc ccc ccc@{}}\toprule
& \multicolumn{3}{c}{Activity (SSv2 top-1)}
& \multicolumn{3}{c}{Detection (VID-5 AP$_{50}$)}
& \multicolumn{3}{c}{Tracking (LaSOT AUC)} \\
\cmidrule(lr){2-4}\cmidrule(lr){5-7}\cmidrule(lr){8-10}
PPP & 0.01 & 0.03 & 0.1 & 0.01 & 0.03 & 0.1 & 0.01 & 0.03 & 0.1 \\
\midrule
\multicolumn{10}{@{}l}{\emph{$K=1$}} \\
PhotonJEPA (ours) & \textbf{26.6} & \textbf{30.2} & \textbf{31.6} & \textbf{15.7} & \textbf{21.8} & \textbf{26.3} & \textbf{31.9} & \textbf{37.5} & 39.0 \\
Raw & 3.2 & 7.4 & 11.0 & 2.7 & 5.7 & 9.0 & 20.2 & 25.6 & 29.9 \\
Short & 5.9 & 10.6 & 14.6 & 4.0 & 6.7 & 9.9 & 22.7 & 26.9 & 31.3 \\
Accum. & 4.4 & 8.6 & 11.9 & 3.6 & 5.7 & 8.7 & 23.5 & 27.7 & 30.8 \\
Recon.\ bit2bit & 8.6 & 11.6 & 14.7 & 6.6 & 10.8 & 17.8 & 25.1 & 29.0 & 32.8 \\
Recon.\ QBP & 3.6 & 5.4 & 9.2 & 3.4 & 5.0 & 8.7 & 22.2 & 25.1 & 29.1 \\
Spec.\  & 0.6 & 1.0 & 1.9 & 3.0 & 3.9 & 5.4 & 29.7 & 35.5 & 38.9 \\
FT Spec.\  & 8.5 & 10.5 & 11.9 & 6.6 & 8.4 & 11.1 & 30.8 & 36.6 & \textbf{40.2} \\
QNN & 4.3 & 5.5 & 5.6 & 2.3 & 2.4 & 2.8 & 16.5 & 23.8 & 29.0 \\
Sup.\ JEPA & 5.2 & 8.4 & 9.6 & 9.3 & 14.7 & 20.5 & 26.8 & 32.5 & 36.4 \\
\midrule
\multicolumn{10}{@{}l}{\emph{$K=4$}} \\
PhotonJEPA (ours) & \textbf{30.8} & \textbf{32.2} & \textbf{32.4} & \textbf{26.8} & \textbf{32.8} & \textbf{39.5} & \textbf{45.7} & 47.4 & 50.2 \\
Raw & 11.3 & 17.9 & 22.2 & 8.3 & 13.8 & 20.0 & 27.1 & 32.0 & 36.4 \\
Short & 12.7 & 19.1 & 23.4 & 9.2 & 15.0 & 20.6 & 28.7 & 33.9 & 37.5 \\
Accum. & 9.3 & 13.9 & 17.4 & 8.4 & 14.5 & 19.0 & 28.9 & 34.2 & 37.9 \\
Recon.\ bit2bit & 15.4 & 22.4 & 26.5 & 16.7 & 22.7 & 31.9 & 34.2 & 37.6 & 39.3 \\
Recon.\ QBP & 6.9 & 11.7 & 15.6 & 6.0 & 12.1 & 18.9 & 24.7 & 29.8 & 33.3 \\
Spec.\  & 2.5 & 5.2 & 8.2 & 5.4 & 7.0 & 10.1 & 43.6 & 50.2 & 55.5 \\
FT Spec.\  & 11.7 & 14.2 & 15.1 & 8.3 & 9.6 & 11.8 & 45.0 & \textbf{50.7} & \textbf{56.5} \\
QNN & 5.1 & 6.2 & 7.2 & 2.7 & 2.8 & 2.8 & 18.4 & 28.5 & 36.3 \\
Sup.\ JEPA & 7.4 & 11.5 & 14.8 & 22.2 & 30.2 & 36.8 & 33.4 & 38.1 & 40.1 \\
\midrule
\multicolumn{10}{@{}l}{\emph{$K=8$}} \\
PhotonJEPA (ours) & \textbf{31.5} & \textbf{32.2} & \textbf{32.9} & 31.8 & 36.7 & \textbf{45.6} & 47.0 & 49.8 & 52.0 \\
Raw & 15.7 & 22.7 & 25.5 & 12.2 & 20.8 & 28.0 & 30.3 & 34.7 & 38.6 \\
Short & 17.0 & 24.8 & 26.7 & 11.8 & 19.5 & 25.5 & 32.3 & 35.9 & 39.1 \\
Accum. & 13.2 & 18.5 & 21.4 & 11.3 & 18.4 & 22.8 & 30.9 & 36.0 & 38.6 \\
Recon.\ bit2bit & 19.0 & 26.1 & 28.3 & 21.2 & 30.7 & 42.1 & 35.8 & 40.0 & 43.0 \\
Recon.\ QBP & 10.1 & 16.1 & 20.2 & 8.8 & 19.0 & 23.7 & 27.3 & 34.3 & 38.0 \\
Spec.\  & 4.5 & 7.7 & 12.1 & 6.8 & 9.5 & 14.2 & 47.3 & 52.5 & \textbf{59.1} \\
FT Spec.\  & 13.6 & 16.2 & 16.6 & 13.8 & 17.4 & 20.8 & \textbf{48.9} & \textbf{53.1} & 58.9 \\
QNN & 6.0 & 7.6 & 8.8 & 3.6 & 3.9 & 4.4 & 17.3 & 30.9 & 41.8 \\
Sup.\ JEPA & 8.9 & 13.9 & 16.0 & \textbf{33.2} & \textbf{37.8} & 45.2 & 36.6 & 41.6 & 42.3 \\
\midrule
Clean frames: JEPA / Spec.
& \multicolumn{3}{c}{32.9 / 29.9}
& \multicolumn{3}{c}{56.0 / 53.4}
& \multicolumn{3}{c}{46.7 / 73.1} \\
\bottomrule
\label{tab:supp_main_k}
\end{tabular}

\caption{\textbf{Results for $\mathbf{K=1,4,8}$.} Results across tasks, photons per pixel (PPP), and methods for each $K$, the number of binary exposures averaged per frame. Bold: best photon-input result per $K$, task, and PPP. PhotonJEPA leads on activity recognition at every $K$ and PPP, and on detection everywhere except $K=8$ at PPP 0.01 and 0.03, where supervised JEPA is higher. On tracking, it leads at $K=1$ for PPP 0.01 and 0.03 and at $K=4$ for PPP 0.01; elsewhere, OSTrack applied to bit2bit reconstructions is higher (\cref{sec:main}). The last row gives clean-frame references: the frozen V-JEPA~2.1 probe and the task specialist on clean intensity images.}
\label{tab:main}
\end{table*}
 
\subsection{Temporal context and photon allocation}
\label{sec:temporal}
 
We vary the number of input frames $T$ and the number of independent
exposures per frame $K$; \cref{tab:kn} reports frozen-encoder probe
results for this grid.
 
\paragraph{Window length and exposures per frame.}
On SSv2, window length has a large effect: with $K=1$, top-1
accuracy rises from 7.75 at $T=8$ and 17.05 at $T=16$ to 28.44 at
$T=32$. At $T=32$, increasing $K$ gives smaller gains. At an equal
total of 32 exposures per pixel, $K=1,T=32$ scores 16.35 points above
$K=4,T=8$. VID shows the opposite pattern: performance benefits
more from increasing $K$ than from extending $T$. The interaction
between $K$ and $T$ is small: the $K=8$-versus-$K=1$ gain is larger
at $T=8$ than at $T=32$ by $+0.86$ points on SSv2 and $+0.58$ AP$_{50}$ on VID.
 
\paragraph{Photon allocation over time.}
To test whether temporal extent matters at a fixed photon
budget, we hold the expected photons per clip fixed and either
concentrate them in the last $n$ frames, removing the older frames, or
spread them over all 32 frames. We evaluate activity recognition on
SSv2, averaging nominal PPP 0.01 and 0.03. Spreading is better by
12.38 points at $n{=}8$ and 7.43 at $n{=}16$, and a sensitivity check
at PPP 0.1 gives the same direction. Because the concentrated clips
are also shorter, this comparison changes both temporal extent and
per-frame allocation.
 
\paragraph{Can the features support reasoning over longer sequences?}
We built a task from SSv2 clips that requires information spread over
256 frames. Each example is a sequence of eight 32-frame windows, each
encoded independently by the frozen PhotonJEPA encoder into a single
feature. The first seven windows contain two cue actions from
different classes, drawn from four fixed cue classes (\eg, ``pouring
something into something''), mixed with distractor actions (\eg,
``approaching something with your camera''); the final window
contains no cue. Each question asks for the class of either
the first or the second cue. To answer both kinds of question, the
model must remember both cues and their order, and the final window
alone does not contain the answer. Answers come from a 4-way
classifier over the cue classes, so chance accuracy is 25\%.

The eight window features are projected to fixed-dimensional observation vectors and fed, in order, to a GRU. The observation projection, GRU, and task probe are trained jointly, while the photon adapter and encoder remain frozen. At PPP 0.1, the GRU reaches 72.3\% accuracy. A probe on the final window alone reaches 26.0\%, and a probe on the average of all eight window features reaches 41.6\%. We also altered the history fed to the trained GRU at test time, without retraining it: removing the preceding windows reduces accuracy to 24.7\%, replacing them with another example's history reduces it to 23.7\%, and shuffling the correct history reduces it to 46.7\%, a drop of 25.6 points. PhotonJEPA features thus preserve information that a recurrent model can use over 256-frame sequences.
 
\begin{table}[t]\centering\scriptsize\setlength{\tabcolsep}{4.5pt}
\caption{\textbf{$K{\times}T$ grid}, mean of PPP 0.01/0.03. Shorter windows use natively shorter inputs (main paper, Fig.~4): on SSv2, the last $T$ frames of each clip; on VID, the 32-frame window split into $32/T$ consecutive $T$-frame windows, so $T$ is the total context around each scored frame rather than its history.}
\begin{tabular}{@{}l ccc c ccc@{}}\toprule
& \multicolumn{3}{c}{SSv2 top-1, $T=$} && \multicolumn{3}{c}{VID-5 AP$_{50}$, $T=$}\\
\cmidrule(lr){2-4}\cmidrule(lr){6-8}
& 8 & 16 & 32 && 8 & 16 & 32 \\\midrule
$K=1$ & 7.75 & 17.05 & 28.44 && 10.93 & 13.77 & 18.75\\
$K=4$ & 12.09 & 22.94 & 31.48 && 21.50 & 28.19 & 29.79\\
$K=8$ & 12.02 & 23.47 & 31.85 && 27.05 & 32.92 & 34.29\\\bottomrule
\end{tabular}

\label{tab:kn}\end{table}
 
\subsection{Architecture and training}
\label{sec:abl}
 
\cref{tab:abl} reports the ablation runs. Each is trained for 2,000
updates and changes one part of our design: the photon adapter, its
input statistics, the encoder and its initialization, the objective,
or the teacher observation. All runs share one 2k-update
recipe, which starts from the original V-JEPA~2.1 weights with a
freshly initialized photon adapter, LoRA updates, and predictor.
Unlike the main model, which adds the reference loss with $\lambda_{\mathrm{ref}}=0.0342$ (\cref{sec:impl}),
this recipe applies to 8 of the 32 clips per
update with $\lambda_{\mathrm{ref}}=0.00654$. That weight was
calibrated once in the same way, before the first update of the
reference run, and is shared by every arm; it is held constant, with
only the global 100-update learning-rate warm-up. The ``w/o reference
stream'' arm removes the reference pass entirely. Beyond the
ablations in the main paper (Tab.~2), the table includes two further
studies: additional photon statistics in the adapter and the
teacher's photon budget.
 
\paragraph{Additional photon statistics.}
To test photon statistics from prior non-learned methods, such
as local spatiotemporal pooling \cite{fossum2016quanta,ma2020qbp} and exponential averaging
\cite{zhang2024streaming} (main paper, Sec.~6), we added four channels to our adapter: a
long-window accumulation~\cite{yang2012bits,ingle2019highflux}; an auto-exposed
local rate, which normalizes by local brightness as in burst methods
such as QBP \cite{ma2020qbp}; a slow exponential moving average, as used in
SQS \cite{zhang2024streaming}; and a frame-clock channel, which encodes temporal position
rather than photon statistics. None measurably changed
performance (\cref{tab:abl}), possibly because the CNN stem learns
equivalent statistics implicitly.
 
\paragraph{Teacher photon budget.}
The main model uses an independent teacher capture at 0.3 PPP.
Raising the teacher budget to 1.0 PPP lowers performance on every
task: SSv2 by 13.9, VID by 10.5, and LaSOT by 5.6. A
teacher-input pixel is saturated when every binary exposure averaged
into its frame registered a photon ($k_{t,u}=K$), so it cannot
represent anything brighter; 33.2\% of teacher-input pixels are
saturated at 1.0 PPP, compared with 3.5\% at 0.1 PPP, 11.1\% at 0.3 PPP (our setting), and 1.0\% at
0.03 PPP.
At 1.0 PPP, the effective rank~\cite{roy2007effective} of the
student's features also falls from 62.3 to 29.7, a partial
dimensional collapse. Because student budgets never exceed 0.3 PPP,
the teacher's EMA adapter is also applied out of distribution at
1.0 PPP, which may contribute to this drop. Lowering the teacher
budget has smaller effects: at 0.1 PPP, SSv2 and LaSOT change by
$-0.21$ and $-0.20$, and VID by $-1.34$; at
0.03 PPP, VID drops by 3.74 and LaSOT by 1.30. A teacher that sees the
student's own capture lowers SSv2, VID, and LaSOT by 1.91, 2.54, and
0.60, and an independent capture at the student's budget lowers them
by 1.11, 2.74, and 1.00.
 
\begin{table*}[t]\centering\scriptsize\setlength{\tabcolsep}{6pt}
\begin{tabular}{@{}lccc@{}}\toprule
Variant (2k updates) & Activity (SSv2) & Detection (VID-5) & Tracking (LaSOT) \\\midrule
Ours, 2k-update recipe & 23.11 & 16.24 & 33.10 \\
\midrule
\multicolumn{4}{@{}l}{\emph{Encoder, adapter and objective ($\Delta$ vs.\ Ours)}} \\
w/o adaptation (frozen backbone) & $-3.96$ & $-2.64$ & $-0.69$ \\
Projection only (no CNN, no statistics) & $-0.71$ & $-3.44$ & $-2.74$ \\
w/o reference stream & $-1.77$ & $-1.62$ & $-0.15$ \\
w/o JEPA loss & $-2.18$ & $-1.32$ & $-1.18$ \\
\midrule
\multicolumn{4}{@{}l}{\emph{Statistics added to adapter ($\Delta$ vs.\ Ours)}} \\
+ slow EWMA & $+0.1$ & $+0.4$ & $-0.6$ \\
+ auto-exposed rate & $+0.6$ & $-0.7$ & $-0.9$ \\
+ frame clock & $+0.9$ & $-0.2$ & $-2.4$ \\
+ long accum.\ & $+0.3$ & $+1.4$ & $-0.5$ \\
\midrule
\multicolumn{4}{@{}l}{\emph{No pretraining ($\Delta$ vs.\ Ours)}} \\
Random-init ViT-B, fully trained & $-17.63$ & $-13.14$ & $-18.84$ \\
\midrule
\multicolumn{4}{@{}l}{\emph{Teacher observation ($\Delta$ vs.\ Ours)}} \\
Same capture as student, student budget & $-1.91$ & $-2.54$ & $-0.60$ \\
Independent capture, student budget & $-1.11$ & $-2.74$ & $-1.00$ \\
Independent, teacher PPP 0.03 & $-0.31$ & $-3.74$ & $-1.30$ \\
Independent, teacher PPP 0.1 & $-0.21$ & $-1.34$ & $-0.20$ \\
Independent, teacher PPP 0.3 (= ours) & 0.00 & 0.00 & 0.00 \\
Independent, teacher PPP 1.0 & $-13.91$ & $-10.54$ & $-5.60$ \\
\bottomrule
\end{tabular}

\caption{\textbf{Ablations} ($K{=}1$, mean of PPP 0.01/0.03), each trained for 2,000 updates with the recipe in \cref{sec:abl}. Rows below the first give changes relative to that recipe. The random-initialized ViT-B row trains every backbone weight.}
\vspace{-4mm}
\label{tab:abl}\end{table*}

\section{Real-world evaluation}
\label{sec:rw}
 
\paragraph{Captures and labels.}
We evaluate on SwissSPAD2 captures from photoev \cite{sundar2024generalized} and Burst
Vision \cite{ma2023burst}. These captures have no human annotations. For
detection, we use consensus boxes from OWLv2~\cite{minderer2023owlv2},
Faster R-CNN v2 \cite{ren2015faster}, and Grounding DINO~\cite{liu2024gdino},
requiring at least two of the three detectors to agree. As described
in the main paper, the detectors run on clean reference images, which
we reconstruct with QBP \cite{ma2020qbp} from the full sequences. The labels
are therefore model-generated and should be treated as approximate.
The bit2bit model used in the reconstruction-first baseline was
trained on simulated data.
 
\paragraph{Detection.}
Real-world detection uses heads re-fit on the frozen encoder
for real-world classes, not the five-class VID head. Results come from a head for car, bicycle,
and person, trained on simulated photons from
UA-DETRAC~\cite{wen2020uadetrac}, ImageNet-VID \cite{russakovsky2015imagenet}, VisDrone-VID~\cite{zhu2022visdrone}, and
DanceTrack~\cite{sun2022dancetrack}. For these results, the 922 consensus boxes span nine
capture pools, and 611 of them are cars. The reported AP$_{50}$ is a
box-weighted mean of per-pool, per-class AP$_{50}$. 
 
\paragraph{Tracking.}
Tracking uses the simulation-trained tracking head at
$256\times256$. Each scored track starts from its consensus
pseudo-ground-truth box and covers 32 frames as 16 two-frame steps; we
score the 31 frames after initialization against the consensus
pseudo-ground truth. Frames without pseudo-ground truth are dropped from evaluation. The reported success AUC is a track-weighted mean
of per-group results, not an AUC computed over one pooled set of
tracks. The tracking demos in main-paper Figs.~1 and 3 instead start
from the model's top-1 detection and are not scored.
 
\section{Additional qualitative results}
\label{sec:qual}
 
\cref{fig:qual} shows 12 additional LaSOT windows at $K=1$, four per
PPP, using PhotonJEPA's probes without retraining. Each row also
shows the window's final binary frame, the integrated input, and the
bit2bit reconstruction from the same photons. The reconstructions
generally preserve static layout but can blur or erase small moving
targets. Across 200 SSv2 evaluation clips, bit2bit retains 48\%,
58\%, and 69\% of the clean video's temporal-difference energy at PPP
0.01, 0.03, and 0.1, respectively. \cref{fig:blur} shows
reconstructions for each dataset at PPP 0.01. In the SSv2 example,
the reconstructions at $t=15$ and $t=31$ look alike even though an
object appears in the clean video.

\end{document}